\documentclass{article}

\usepackage{microtype}
\usepackage{graphicx}
\usepackage{subcaption}
\usepackage{booktabs} 
\usepackage{multirow}

\usepackage{hyperref}

\usepackage[preprint]{icml2027}

\usepackage{amsmath}
\usepackage{amssymb}
\usepackage{mathtools}
\usepackage{amsthm}
\usepackage{tcolorbox}
\newcounter{observation}
\newcommand{\observation}[1]{%
  \begin{tcolorbox}[colback=violet!8, colframe=violet!65!black,
    boxrule=0.45pt, arc=7.5pt, boxsep=0pt,
    left=6pt, right=6pt, top=4pt, bottom=4pt,
    before skip=6pt, after skip=6pt]
    \refstepcounter{observation}\textbf{Observation~\theobservation.} #1
  \end{tcolorbox}%
}

\usepackage[capitalize,noabbrev]{cleveref}

\theoremstyle{plain}

\theoremstyle{definition}

\theoremstyle{remark}

\usepackage[textsize=tiny]{todonotes}

\icmltitlerunning{Not Every Loop Needs Every Bit: Adaptive Low-Bit Reuse for Looped Language Models}

\begin{document}

\twocolumn[
  \icmltitle{Not Every Loop Needs Every Bit: \\Adaptive Low-Bit Reuse for Looped Language Models}



  \icmlsetsymbol{equal}{*}

  \begin{icmlauthorlist}
    \icmlauthor{Xiangyang Yin}{nyu-c}
    \icmlauthor{Xingyu Liu}{nyu-t}
    \icmlauthor{Yulu An}{nyu-t}
  \end{icmlauthorlist}

  \icmlaffiliation{nyu-c}{Courant Institute School of Mathematics, Computing, and Data Science, New York University}
  \icmlaffiliation{nyu-t}{Tandon School of Engineering, New York University}

  \icmlcorrespondingauthor{Xiangyang Yin}{shawn.yin@nyu.edu}

  \icmlkeywords{Machine Learning, ICML}

  \vskip 0.3in
]



\printAffiliationsAndNotice{}  

\begin{abstract}
  Looped language models store a shared block of weights once but read it repeatedly to generate each token.
  We study the trade-off between accuracy and the number of weight bits read per token while keeping the stored weights and loop count fixed.
  We find that the lowest bits of shared weights often make similar corrections to a layer's output across consecutive loops, allowing later loops to reuse an earlier correction without rereading those bits.
  By choosing when to read the lowest bits and which layers reuse their corrections, \textbf{\textit{EchoQuant}} enables a single 4-bit model to operate at read budgets between 3 and 4 bits per shared weight per loop.
  Across four models and three quantization methods, reading all 4 bits in two loops per token instead of every loop reduces shared weight reads by 13.7\% on average, with a drop of 0.33 percentage points in mean accuracy.
  Our GPU implementation achieves up to a $2.80\times$ decoding speedup over 3-bit Humming.
\end{abstract}

\section{Introduction}

\suppressfloats[t]
\begin{figure}[t]
  \centering
  \includegraphics[width=\columnwidth]{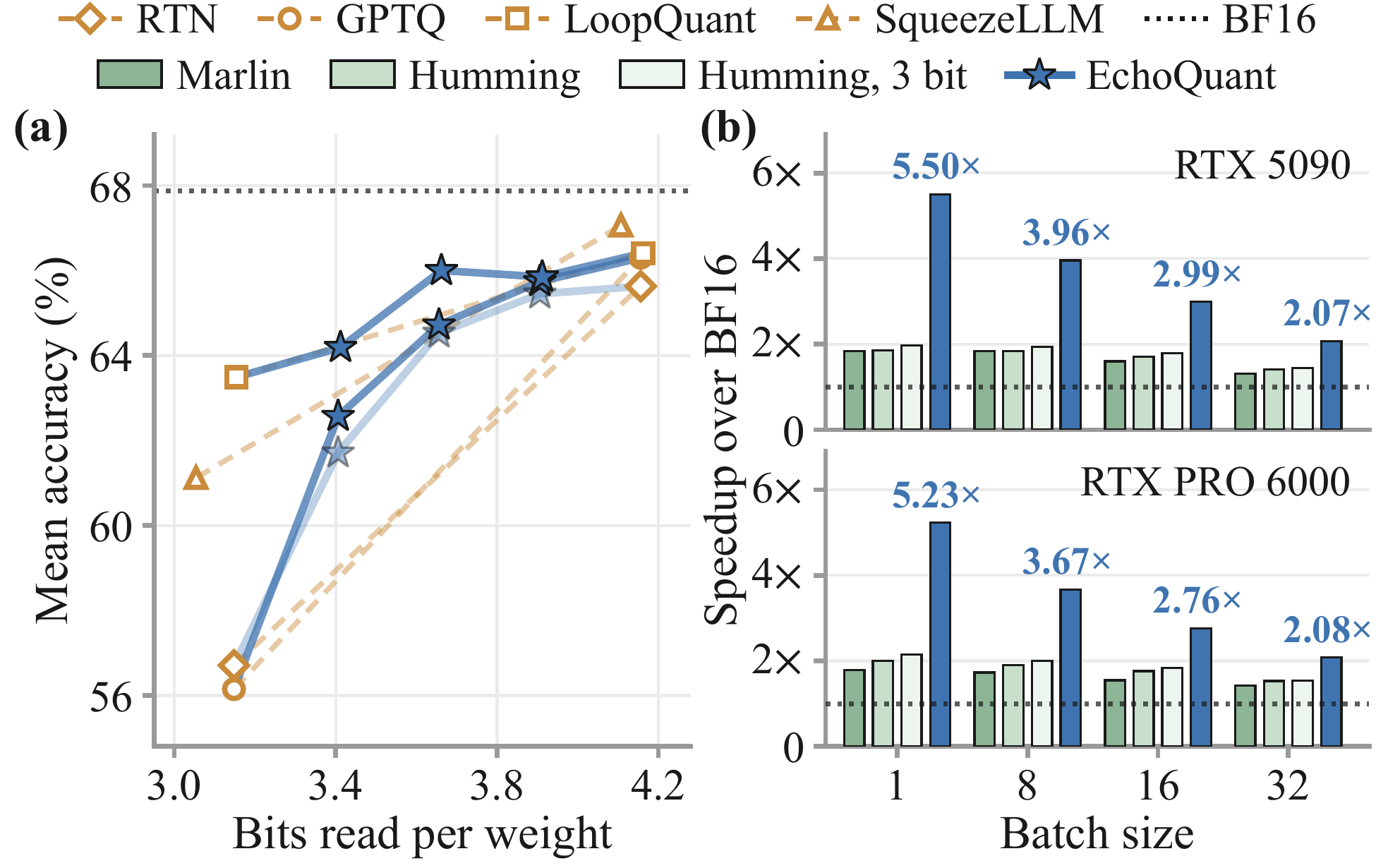}
  \caption{Ouro-2.6B. (a) Mean accuracy on five tasks. (b) Decoding speedup with one full read and a 256-token context.}
  \label{fig:marketing}

\end{figure}

Large language models (LLMs) can improve their reasoning accuracy by using more computation at inference time~\citep{geiping2025scalingtesttimecomputelatent,zhu2026scalinglatentreasoninglooped}. Looped Transformers do so by repeatedly applying a shared block of layers to each token's hidden state~\citep{dehghani2019universaltransformers,giannou2023loopedtransformersprogrammablecomputers}. Several recent open-weight LLMs use this architecture to increase their effective depth without adding parameters~\citep{fishman2026dory104bloopednormalizedgpt,thinkingmachines2026inkling2mini,zai2026glm54}. At small batch sizes, however, reading the shared weights in every loop can make decoding memory-bound~\citep{kolawole2026tiltedbowlslipperyslope}.

\begin{figure*}[t]
  \centering
  \includegraphics[width=\textwidth]{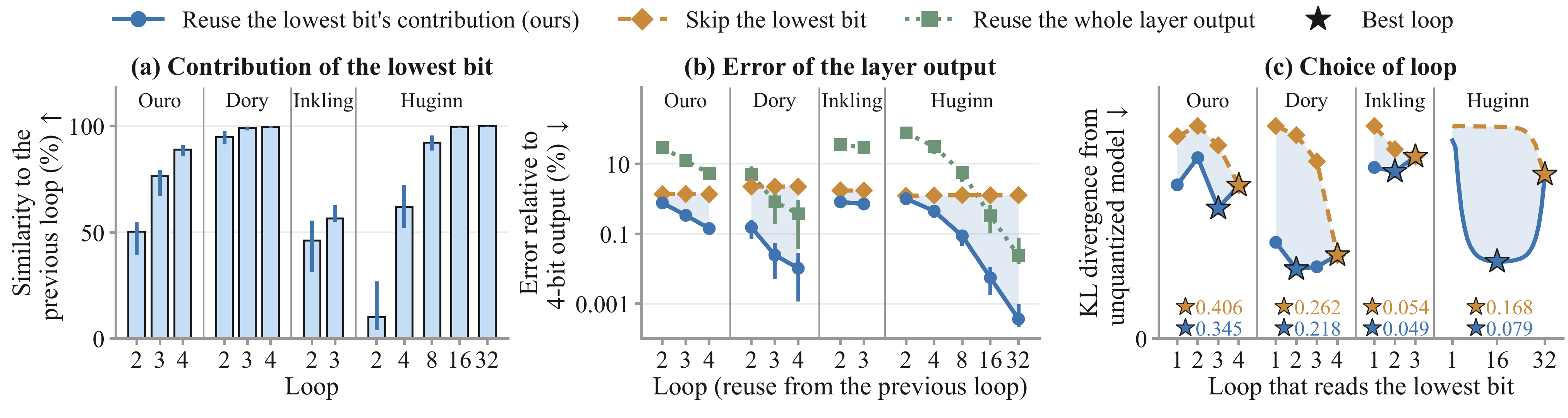}
  \caption{4-bit round-to-nearest quantization. (a) Similarity of the LSB contribution between consecutive loops. (b) Relative squared error in the layer output. (c) KL divergence as we vary which loop reads all 4 bits.}
  \label{fig:motivation}

\end{figure*}

Weight quantization reduces the cost of these reads by storing fewer bits per weight~\citep{frantar2023gptqaccurateposttrainingquantization,lin2026awqactivationawareweightquantization}. Model size tells us whether the weights fit in memory, but it can be a poor measure of how much data we read per token. For example, Huginn~\citep{geiping2025scalingtesttimecomputelatent} has a smaller shared block than Ouro-2.6B~\citep{zhu2026scalinglatentreasoninglooped}. Yet at the same precision, Huginn reads more bits from its block per token because it runs more loops. Even within one model, storing a bit and reading it are separate decisions. Discarding the bit during quantization removes it from every loop. Storing it separately~\citep{park2024anyprecisionllmlowcostdeployment} lets one loop skip it while leaving it available to the others. With the quantized weights and loop count fixed, we can thus study how accuracy varies with the \emph{read budget}, measured in weight bits per token. If a bit is worth storing for some loops, do we need to read it in all of them?

A bit has the same value in every loop, but its contribution to a linear layer's output depends on the input. Each loop updates the hidden state, so a result computed in one loop may already be inaccurate in the next. Yet in many layers, we find that the least significant bits (LSBs) of the weights make nearly the same small correction to the output across successive loops. A later loop can then reuse this correction while recomputing the rest of the output on the new input. This changes when a read is most valuable. Without reuse, saving a single LSB read for the last loop best preserves the unquantized model's predictions. With reuse, an earlier read can benefit several loops and give a closer match.

We introduce \textbf{\textit{EchoQuant}}, which selects a schedule for each read budget during calibration. Each schedule specifies which loops read all 4 bits and which layers reuse an earlier LSB contribution when reading only 3 bits. We can switch schedules at inference without requantizing the model or changing the loop count. Since all schedules use the same storage, comparing accuracy against model size favors only the most accurate one. Yet the best choice can change with the read budget. A single 4-bit model can thus occupy multiple points on the Pareto frontier of accuracy versus bits read per shared weight per loop (Figure~\ref{fig:marketing}a).

We summarize our main contributions below.\nopagebreak
\begin{itemize}
  \item We find that the lowest bits of shared weights often make similar corrections to layer outputs across loops. A single read can thus serve several loops.
  \item EchoQuant meets different read budgets with the same 4-bit weights by choosing when to read all 4 bits and which layers reuse earlier corrections.
  \item Our GPU kernel adds the product of 3-bit weights and the input change to a cached output. EchoQuant decodes up to $2.80\times$ as fast as 3-bit Humming.
\end{itemize}
\section{Related Work}

\paragraph{Looped Transformers.} Looped Transformers increase effective depth by repeatedly applying a shared block of layers~\citep{dehghani2019universaltransformers,giannou2023loopedtransformersprogrammablecomputers}. Several recent open-weight models use this design~\citep{geiping2025scalingtesttimecomputelatent,zhu2026scalinglatentreasoninglooped,fishman2026dory104bloopednormalizedgpt,thinkingmachines2026inkling2mini,zai2026glm54}. Rereading the shared weights can make decoding memory-bound at small batch sizes~\citep{kolawole2026tiltedbowlslipperyslope}. WaveFront Decoding~\citep{ha2026wavefrontdecodingparallelizedselfspeculative} amortizes weight reads across tokens at different loop depths. EchoQuant reduces the number of bits read across loops for the same token.

\paragraph{Weight Quantization.} Weight quantization aims to reduce storage and memory traffic while preserving accuracy. Some methods use fixed integer~\citep{frantar2023gptqaccurateposttrainingquantization,lin2026awqactivationawareweightquantization,ashkboos2024quarotoutlierfree4bitinference,liang2026paroquantpairwiserotationquantization} or floating-point grids~\citep{kuzmin2024fp8quantizationpowerexponent,Liu_2023,xia2024fp6llmefficientlyservinglarge}. Others adapt the grid to the weights. SqueezeLLM~\citep{kim2024squeezellmdenseandsparsequantization} uses sensitivity-weighted $k$-means, while \mbox{CodeQuant}~\citep{yin2026codequantunifiedclusteringquantization} and \mbox{CodeQuant2}~\citep{liu2026codequant2enhancedoutliermitigation} refine cluster centroids to match full-precision outputs. Static mixed precision assigns more bits to sensitive layers~\citep{dong2019hawqhessianawarequantization} or weight columns~\citep{lee2024owqoutlierawareweightquantization}. Any-Precision LLM~\citep{park2024anyprecisionllmlowcostdeployment} varies precision by reading selected bit planes.

In looped Transformers, Trajectory~GPTQ~\citep{li2026quantizingloopedtransformersfeedback} calibrates shared weights on inputs from multiple loops. LoopQuant~\citep{zhao2026loopquantaccurateefficientposttraining} varies activation precision by loop, while \citet{kolawole2026tiltedbowlslipperyslope} switch to a higher-precision copy of the weights in the final loops. With the quantized weights fixed, we study how reuse across loops affects accuracy at a given read budget.

\paragraph{Computation Reuse.} Reusing intermediate results saves computation but can reduce accuracy when inputs change. The challenge is to identify which parts to recompute. Diffusion models skip entire blocks by reusing their outputs across denoising steps~\citep{ma2023deepcacheacceleratingdiffusionmodels,wimbauer2024cachecanacceleratingdiffusion}. Language models can also reuse parts of a passage's KV cache when the preceding text changes~\citep{gim2024promptcachemodularattention,yao2025cacheblendfastlargelanguage}. EchoQuant applies this idea within a dot product. Later loops can reuse the contribution of the least significant weight bits without rereading them.

\section{Motivation}

A conventional dense Transformer stores $B$ bits of weights and quantization metadata and reads them once per token. In a looped Transformer, $b$ of those bits belong to a shared block that runs $T$ times. The model therefore reads $(B-b)+Tb$ bits per token. For example, Huginn~\citep{geiping2025scalingtesttimecomputelatent} stores its 4-bit shared weights in 0.85\,GB but reads 27.2\,GB from this block over 32 loops per token. With the stored weights and loop count fixed, can we reduce these repeated reads while preserving downstream accuracy?

To find out, we first examine how much new information rereading a bit provides. Although the weights stay fixed, the input changes across loops, so the same bit can contribute differently to the layer output. We start with the least significant bit (LSB) because flipping it makes the smallest possible change to a 4-bit quantized weight. For each linear layer in loop~$t$, we compute the output twice on the same input, once with all 4 bits per weight and once without the LSBs. The difference between the two outputs is the \emph{LSB contribution} $c_t$. Figure~\ref{fig:motivation}a shows how closely $c_t$ matches $c_{t-1}$ in the same layer (see Appendix~\ref{app:reuse-error} for the similarity measure). In Dory1.0-4B~\citep{fishman2026dory104bloopednormalizedgpt}, median similarity exceeds 90\% in loop~2. In Huginn, it rises from about 10\% in loop~2 to over 90\% in loop~8.

\observation{As the model iterates, LSB contributions in consecutive loops become more similar. Some models reach high similarity earlier than others.}

This similarity suggests that the previous loop already provides some of the information we gain by rereading the LSBs. Reusing earlier results could therefore reduce weight reads while preserving model performance. But which part of the computation should we reuse? If consecutive loops also produce similar layer outputs, reusing the entire output would save all weight reads for that layer. To compare these choices, we measure error relative to $y_t$, the layer output computed with 4-bit weights in loop~$t$. Omitting the LSBs removes their entire contribution $c_t$. If we use $c_{t-1}$ to estimate $c_t$, the error is just the change $c_t-c_{t-1}$ between loops. The relative squared error then factors into two terms (see Appendix~\ref{app:reuse-error} for the derivation).
\[
\frac{\|c_t-c_{t-1}\|_F^2}{\|y_t\|_F^2}
=\underbrace{\frac{\|c_t\|_F^2}{\|y_t\|_F^2}}_{\text{relative size of }c_t}
\cdot\underbrace{\frac{\|c_t-c_{t-1}\|_F^2}{\|c_t\|_F^2}}_{\text{relative change in }c_t}.
\]
Even a large relative change in a small contribution can have little effect on the layer output. Figure~\ref{fig:motivation}b compares the errors from omitting the LSBs, reusing their contribution, and reusing the full output. In loop~4 of Ouro-2.6B~\citep{zhu2026scalinglatentreasoninglooped}, reusing the full output of loop~3 yields a relative squared error of 4.1--6.8\% across datasets. Recomputing the output with just the upper 3 bits reduces the error to 1.3--1.5\%. Adding the LSB contribution from loop~3 lowers the error further to 0.10--0.19\% without reading any additional weight bits. In each layer, the squared relative change in $c_t$ gives the fraction of the squared error from omission that remains after reuse. A ratio below 1 favors reuse.

\observation{The LSB contribution is small relative to the layer output and similar across consecutive loops. Both properties keep the error from reuse low.}

This analysis leaves one question open. In the Ouro-2.6B example, loop~4 can reuse the LSB contribution from loop~3 only because we read the LSBs in loop~3. If we can read them only once, would it be better to wait until loop~4? An earlier read could benefit more loops. Yet LSB contributions are often less similar early on (Observation~1). Even small changes between adjacent loops can add up.

We therefore fix the read budget and vary the position of the \emph{anchor}, the only loop that reads all 4 bits per weight. Without reuse, all other loops omit the LSBs. With reuse, later loops add the anchor's LSB contribution only in linear layers where it reduces output error on calibration data. On separate calibration windows, we measure the mean KL divergence from the unquantized model's predictions.

Without reuse, the last loop minimizes KL divergence in all four models (Figure~\ref{fig:motivation}c). Allowing reuse changes which loop is best. In Ouro-2.6B, moving the anchor from loop~4 to loop~3 raises KL divergence from 0.406 to 0.512 without reuse but lowers it to 0.345 with reuse. The best anchor with reuse is loop~3 for Ouro-2.6B but loop~2 for Dory1.0-4B, even though both models run four loops.

\observation{Reuse changes the value of reading the LSBs in each loop. In all four models, the best anchor shifts from the last loop to an earlier one, but the exact position varies by model.}

The value of a weight read depends on what it contributes to the current loop and how much of that contribution later loops can reuse. Looped Transformers thus let us optimize the number and timing of LSB reads at fixed storage precision. Reading all 4 bits in $k$ of $T$ loops and only the upper 3 bits in the rest costs $3+k/T$ bits per shared weight per loop on average, excluding metadata. To preserve as much predictive accuracy as possible at this budget, EchoQuant jointly chooses when to read the LSBs and which linear layers should reuse LSB contributions from earlier loops. The weight format and loop count remain unchanged.

\begin{figure*}[t]
  \centering
  \includegraphics[width=\textwidth]{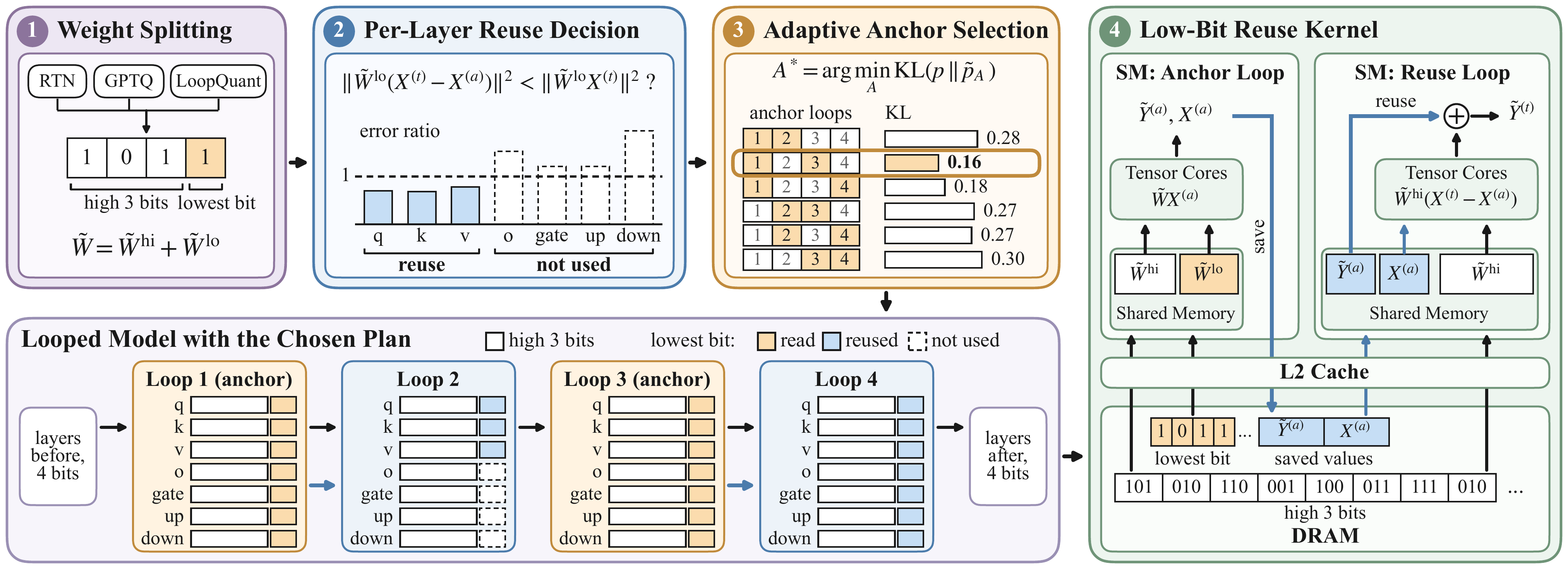}
  \caption{EchoQuant selects which loops read all 4 bits (anchors) and which layers reuse the LSB contribution. For reuse, the kernel caches each layer's input and output at the most recent anchor.}
  \label{fig:system}

\end{figure*}

\section{Methodology}

In EchoQuant (Figure~\ref{fig:system}), all shared linear layers read 4 bits per weight in the same $k$ loops, called \emph{anchors}. In the other $T-k$ loops, they read the upper 3 bits and may reuse the latest anchor's LSB contribution~(\S\ref{sec:low-bit-reuse}). For each anchor set, we identify where reuse reduces output error on calibration data. We then select the schedule that best preserves the unquantized model's predictions~(\S\ref{sec:schedule-selection}). The GPU kernel uses one matrix multiplication per layer per loop~(\S\ref{sec:reuse-kernel}).

\subsection{Low-Bit Reuse}
\label{sec:low-bit-reuse}

\begin{figure}[t]
  \centering
  \includegraphics[width=\columnwidth]{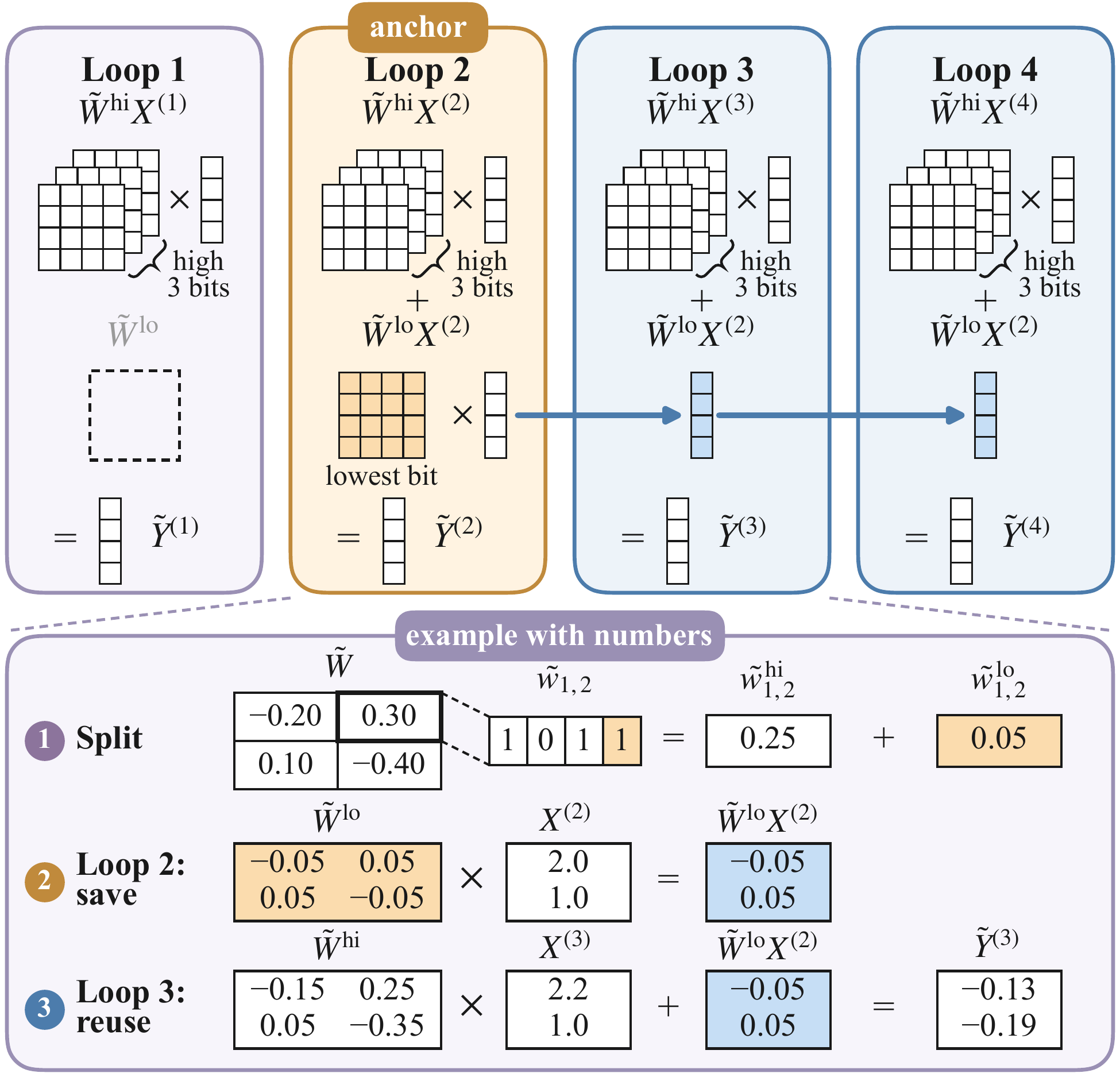}
  \caption{Loops~3 and~4 recompute the product using the upper 3 bits and reuse the LSB contribution from loop~2.}
  \label{fig:algorithm}

\end{figure}

The upper 3 bits of a uniformly quantized 4-bit weight identify two adjacent quantization levels. When we skip the LSB, we use the average of these two levels~\citep{kleinegger2026matgptqefficientaccurateinference}. Reading the LSB shifts this average by $\pm s/2$, where $s$ is the quantization scale. For example, the upper 3 bits in Figure~\ref{fig:algorithm} identify $0.20$ and $0.30$. Their average is $0.25$, and the LSB adds $0.05$ to recover $0.30$. Storing the LSBs separately~\citep{park2024anyprecisionllmlowcostdeployment} lets us vary the read budget without requantization.

Consider a shared linear layer with $d_{\rm in}$ input channels and $d_{\rm out}$ output channels. In loop~$t$, we stack the inputs for $n$ tokens as columns of $X^{(t)}\in\mathbb{R}^{d_{\rm in}\times n}$. For the dequantized 4-bit weight matrix $\widetilde W\in\mathbb{R}^{d_{\rm out}\times d_{\rm in}}$, the full product is
\begin{equation}
  \widetilde W X^{(t)}
  =\widetilde W_{\rm hi}X^{(t)}
  +\underbrace{\widetilde W_{\rm lo}X^{(t)}}_{c_t},
  \label{eq:full-product}
\end{equation}
where $\widetilde W_{\rm hi},\widetilde W_{\rm lo}\in\mathbb{R}^{d_{\rm out}\times d_{\rm in}}$ contain the averages and the LSB adjustments, respectively. The LSB contribution $c_t\in\mathbb{R}^{d_{\rm out}\times n}$ corrects the output computed from the upper 3 bits. This correction depends on $X^{(t)}$ even though $\widetilde W_{\rm lo}=\widetilde W-\widetilde W_{\rm hi}$ stays fixed across loops.

Let $\mathcal A$ be the anchor set. At each anchor, the layer computes the 4-bit product in Equation~\eqref{eq:full-product}. In other loops, it reads the upper 3 bits and either omits $c_t$ or reuses $c_a$ from the most recent anchor. Its output $\widetilde Y^{(t)}\in\mathbb{R}^{d_{\rm out}\times n}$ is
\begin{equation}
  \widetilde Y^{(t)}=
  \begin{cases}
    \widetilde W X^{(t)}, & t\in\mathcal A,\\
    \widetilde W_{\rm hi}X^{(t)}+c_a, & r_t=1,\\
    \widetilde W_{\rm hi}X^{(t)}, & \text{otherwise},
  \end{cases}
  \label{eq:reuse-output}
\end{equation}
where $a=\max\{j\in\mathcal A:j<t\}$ denotes the most recent anchor before loop~$t$, if any. The indicator $r_t$ is 1 if the layer reuses $c_a$ and 0 otherwise.

For the first output entry in Figure~\ref{fig:algorithm}, reading all 4 bits in loop~3 would give a correction of $-0.06$. Reusing the correction of $-0.05$ from loop~2 reduces the absolute error from $0.06$ to $0.01$. Since loop~3 skips the LSBs, $c_2$ remains the most recent correction available in loop~4.

\subsection{Adaptive Schedule Selection}
\label{sec:schedule-selection}

How well $c_a$ approximates $c_t$ depends on the adjustment matrix $\widetilde W_{\rm lo}$ and the change in the layer's input since loop~$a$ (Equation~\eqref{eq:full-product}). The same anchor can thus remain useful longer in one layer than in another. Since reuse and omission both require 3 bits per weight, we can choose between them separately for each layer and loop.

Computing $c_t$ during decoding would require reading the LSBs, so we make this choice during calibration. We collect each layer's inputs $X^{(a)}$ and $X^{(t)}$ from the unquantized model, aligning columns by token. Relative to the full 4-bit output on $X^{(t)}$, the errors are $c_t-c_a$ for reuse and $c_t$ for omission. The ratio of the squared errors is
\begin{equation}
  \rho_{a,t}=
  \frac{\|c_t-c_a\|_F^2}{\|c_t\|_F^2}
  =\frac{\|\widetilde W_{\rm lo}(X^{(t)}-X^{(a)})\|_F^2}
         {\|\widetilde W_{\rm lo}X^{(t)}\|_F^2},
  \label{eq:reuse-ratio}
\end{equation}
where the squared Frobenius norm $\|\cdot\|_F^2$ sums squared errors over tokens and output channels. We reuse $c_a$ ($r_t=1$) only if $\rho_{a,t}<1$, meaning that reuse yields a smaller squared error than using the upper 3 bits alone (Appendix~\ref{app:eq-algorithm}).

With $k$ anchors shared across layers, there are $\binom{T}{k}$ possible anchor sets. To build a schedule for each set, we omit corrections before the first anchor. In each later loop that reads only 3 bits, we apply the reuse test to the most recent anchor's correction in each layer. Equation~\eqref{eq:reuse-ratio} compares reuse and omission on fixed inputs. In the quantized model, however, reusing a correction can change the inputs to subsequent layers and loops. A smaller error in one layer need not improve the final prediction. We therefore compare schedules on a second set of calibration windows and minimize the mean KL divergence between the unquantized and quantized models' next-token distributions,
\begin{equation}
  \mathcal A^\star=\arg\min_{\mathcal A\in\mathcal C_k}
  \frac{1}{N}\sum_{j=1}^N
  D_{\rm KL}\!\left(p_j\,\|\,\widetilde p_{j,\mathcal A}\right),
  \label{eq:anchor-search}
\end{equation}
where $\mathcal C_k$ contains the candidate sets of $k$ anchors (Appendix~\ref{app:eq-algorithm}) and $N$ is the number of token positions scored. At position $j$, $p_j$ is the unquantized model's next-token distribution and $\widetilde p_{j,\mathcal A}$ is the quantized model's distribution for anchor set $\mathcal A$. The selected anchors and per-layer reuse decisions remain fixed throughout decoding.

\subsection{Low-Bit Reuse Kernel}
\label{sec:reuse-kernel}

At anchor $a$, the kernel computes the full output $\widetilde W X^{(a)}$, so it never produces $c_a$ separately. To avoid a second matrix multiplication for $c_a=\widetilde W_{\rm lo}X^{(a)}$, the kernel caches the layer input and output. Substituting $c_a=\widetilde Y^{(a)}-\widetilde W_{\rm hi}X^{(a)}$ into Equation~\eqref{eq:reuse-output} for $r_t=1$ gives
\begin{equation}
  \begin{aligned}
    \widetilde Y^{(t)}
      &=\widetilde W_{\rm hi}X^{(t)}+c_a\\
      &=\widetilde Y^{(a)}
         +\widetilde W_{\rm hi}\bigl(X^{(t)}-X^{(a)}\bigr),
  \end{aligned}
  \label{eq:anchor-update}
\end{equation}
where $X^{(a)}$ and $\widetilde Y^{(a)}$ are the input and output of the same linear layer at the most recent anchor for this token. To reuse $c_a$, the kernel multiplies the input difference by $\widetilde W_{\rm hi}$ and adds the cached output. The kernel overwrites the pair at each anchor, so storage per layer is independent of $k$.

The kernel loads the LSBs only at anchors. When a layer reads its weights once for $n$ tokens, skipping the LSBs saves $d_{\rm in}d_{\rm out}$ bits per loop. To reuse a correction, the kernel also reads $16n(d_{\rm in}+d_{\rm out})$ bits from the cached BF16 inputs and outputs (Appendix~\ref{app:eq-system}).

\section{Experiment}

For each 4-bit checkpoint, we study how accuracy varies with the number of weight bits read per token. Because EchoQuant schedules reads after quantization, it works with different quantizers that use a uniform 4-bit grid. We evaluate it with round-to-nearest (RTN) quantization, GPTQ~\citep{frantar2023gptqaccurateposttrainingquantization}, and LoopQuant~\citep{zhao2026loopquantaccurateefficientposttraining}. Our baselines use these three methods and the dense variant of SqueezeLLM~\citep{kim2024squeezellmdenseandsparsequantization} to quantize the shared weights to 3 or 4 bits.

The loop count is fixed at 4 for \mbox{Ouro-2.6B}~\citep{zhu2026scalinglatentreasoninglooped} and \mbox{Dory1.0-4B}~\citep{fishman2026dory104bloopednormalizedgpt}, 32 for Huginn~\citep{geiping2025scalingtesttimecomputelatent}, and 3 for \mbox{Inkling-2-Mini}~\citep{thinkingmachines2026inkling2mini}. We measure perplexity on \mbox{WikiText-2}~\citep{merity2016pointersentinelmixturemodels} and C4~\citep{raffel2023exploringlimitstransferlearning} and accuracy on MMLU~\citep{hendrycks2021measuringmassivemultitasklanguage}, ARC-Easy and ARC-Challenge~\citep{clark2018thinksolvedquestionanswering}, HellaSwag~\citep{zellers2019hellaswagmachinereallyfinish}, and WinoGrande~\citep{sakaguchi2019winograndeadversarialwinogradschema}. Appendix~\ref{app:downstream-results} reports results for \mbox{Dory1.0-4B} on AIME 2025 and 2026~\citep{aime25,aime26} and GPQA-Diamond~\citep{rein2023gpqagraduatelevelgoogleproofqa}.

To vary the read budget, we use \mbox{$k\in\{1,2,3\}$} anchors for the first three models and \mbox{$k\in\{1,2\}$} for Inkling-2-Mini. For each $k$, we use one calibration subset to decide which layers reuse corrections in each loop and another to rank candidate anchor sets (Section~\ref{sec:schedule-selection}). We report the average bits read per active shared weight per loop, including quantization metadata. Appendix~\ref{app:eval-protocol} describes the baseline configurations and evaluation protocol.

\subsection{Main Result}
\label{sec:main-result}

\begin{table*}[!t]
\caption{EchoQuant reads all 4 bits at anchors and 3 bits in the remaining loops. Across 12 model--quantizer pairs, two anchors reduce shared weight reads by 13.7\% on average and lower mean accuracy by 0.33 percentage points. In (b), ARC-E, ARC-C, Hella, and Wino denote ARC-Easy, ARC-Challenge, HellaSwag, and WinoGrande, respectively.}
\label{tab:downstream}
\centering
\small
\setlength{\aboverulesep}{1.0pt}
\setlength{\belowrulesep}{1.0pt}
\renewcommand{\arraystretch}{1.06}
\setlength{\tabcolsep}{2.5pt}
\begin{tabular*}{\textwidth}{@{\extracolsep{\fill}}lcccccccc@{}}
\toprule
\multicolumn{9}{c}{\textbf{(a) Changes in shared weight reads and mean accuracy, averaged over RTN, GPTQ, and LoopQuant}} \\
\midrule
 & \multicolumn{2}{c}{3 anchors vs.\ 4-bit} & \multicolumn{2}{c}{\textbf{2 anchors vs.\ 4-bit}} & \multicolumn{2}{c}{1 anchor vs.\ 4-bit} & \multicolumn{2}{c}{1 anchor vs.\ 3-bit} \\
\cmidrule(lr){2-3}\cmidrule(lr){4-5}\cmidrule(lr){6-7}\cmidrule(l){8-9}
\textbf{Model} & $\Delta$ Reads & $\Delta$ Acc. (pp) & $\Delta$ Reads & $\Delta$ Acc. (pp) & $\Delta$ Reads & $\Delta$ Acc. (pp) & $\Delta$ Reads & $\Delta$ Acc. (pp) \\
\midrule
Ouro-2.6B (4 loops) & $-6.0\%$ & $-0.43$ & {\boldmath $-12.0\%$} & {\boldmath $-1.03$} & $-18.0\%$ & $-3.29$ & $+8.2\%$ & $+4.04$ \\
Huginn (32 loops) & $-21.8\%$ & $+0.12$ & {\boldmath $-22.5\%$} & {\boldmath $+0.05$} & $-23.3\%$ & $-0.61$ & $+1.3\%$ & $+0.83$ \\
Dory1.0-4B (4 loops) & $-6.0\%$ & $+0.04$ & {\boldmath $-12.0\%$} & {\boldmath $-0.14$} & $-18.0\%$ & $-0.32$ & $+8.2\%$ & $+2.76$ \\
Inkling-2-Mini (3 loops) & \multicolumn{2}{c}{Full reads} & {\boldmath $-8.0\%$} & {\boldmath $-0.19$} & $-16.0\%$ & $-0.78$ & $+10.9\%$ & $+0.56$ \\
\bottomrule
\end{tabular*}
\par\vspace{5pt}
\renewcommand{\arraystretch}{1}
\setlength{\tabcolsep}{3.0pt}
\resizebox{\textwidth}{!}{%
\begin{tabular}{@{}llcc|cc|cccccc@{}}
\toprule
\multicolumn{12}{c}{\textbf{(b) Per-task results with and without EchoQuant ($k=2$) on the same 4-bit weights}} \\
\midrule
 & & & & \multicolumn{2}{c}{PPL $\downarrow$} & \multicolumn{6}{c}{Accuracy (\%) $\uparrow$} \\
\cmidrule(lr){5-6}\cmidrule(l){7-12}
\textbf{Model} & \textbf{Quantizer} & \textbf{Setting} & \textbf{Bits read} & Wiki2 & C4 & MMLU & ARC-E & ARC-C & Hella & Wino & \textbf{Avg.} \\
\midrule
\multirow{6}{*}{Ouro-2.6B} & \multirow{2}{*}{RTN} & -- & 4.156 & 8.609 & 11.501 & 69.42 & 81.52 & 53.50 & 55.83 & 67.88 & 65.63 \\
 &  & w/ EchoQuant & 3.656 & 8.936 & 11.814 & 66.86 & 81.14 & 52.05 & 54.86 & 67.72 & 64.53 \\
\addlinespace[1.6pt]
 & \multirow{2}{*}{GPTQ} & -- & 4.156 & 8.450 & 11.334 & 70.00 & 82.58 & 53.75 & 55.79 & 69.38 & 66.30 \\
 &  & w/ EchoQuant & 3.656 & 8.716 & 11.616 & 66.93 & 81.69 & 51.96 & 54.75 & 68.27 & 64.72 \\
\addlinespace[1.6pt]
 & \multirow{2}{*}{LoopQuant} & -- & 4.162 & 7.864 & 10.809 & 70.32 & 82.45 & 52.90 & 56.93 & 69.46 & 66.41 \\
 &  & w/ EchoQuant & 3.662 & 7.989 & 10.946 & 69.76 & 81.69 & 53.33 & 56.23 & 68.98 & 66.00 \\
\midrule
\multirow{6}{*}{Huginn} & \multirow{2}{*}{RTN} & -- & 4.158 & 9.854 & 12.529 & 26.11 & 68.86 & 33.02 & 48.43 & 59.75 & 47.23 \\
 &  & w/ EchoQuant & 3.221 & 9.895 & 12.568 & 26.65 & 69.23 & 33.11 & 48.18 & 60.77 & 47.59 \\
\addlinespace[1.6pt]
 & \multirow{2}{*}{GPTQ} & -- & 4.158 & 9.730 & 12.372 & 27.25 & 68.64 & 32.85 & 48.72 & 59.75 & 47.44 \\
 &  & w/ EchoQuant & 3.221 & 9.763 & 12.409 & 27.82 & 68.52 & 32.68 & 48.69 & 59.43 & 47.43 \\
\addlinespace[1.6pt]
 & \multirow{2}{*}{LoopQuant} & -- & 4.160 & 9.502 & 12.171 & 28.46 & 68.90 & 33.19 & 49.13 & 60.93 & 48.12 \\
 &  & w/ EchoQuant & 3.222 & 9.517 & 12.196 & 27.48 & 69.53 & 32.85 & 49.22 & 60.46 & 47.91 \\
\midrule
\multirow{6}{*}{Dory1.0-4B} & \multirow{2}{*}{RTN} & -- & 4.156 & 11.606 & 13.879 & 62.66 & 75.25 & 45.65 & 53.85 & 67.96 & 61.07 \\
 &  & w/ EchoQuant & 3.656 & 11.619 & 13.847 & 62.57 & 74.79 & 45.48 & 53.79 & 68.27 & 60.98 \\
\addlinespace[1.6pt]
 & \multirow{2}{*}{GPTQ} & -- & 4.156 & 10.686 & 13.151 & 64.78 & 75.84 & 45.82 & 54.59 & 68.19 & 61.84 \\
 &  & w/ EchoQuant & 3.656 & 10.701 & 13.150 & 64.61 & 75.84 & 45.48 & 54.61 & 68.03 & 61.71 \\
\addlinespace[1.6pt]
 & \multirow{2}{*}{LoopQuant} & -- & 4.161 & 10.339 & 12.910 & 65.33 & 76.56 & 47.10 & 54.98 & 69.22 & 62.64 \\
 &  & w/ EchoQuant & 3.661 & 10.363 & 12.916 & 65.28 & 76.43 & 46.84 & 54.77 & 68.90 & 62.45 \\
\midrule
\multirow{6}{*}{Inkling-2-Mini} & \multirow{2}{*}{RTN} & -- & 4.156 & 6.849 & 9.459 & 77.61 & 88.43 & 63.05 & 58.64 & 72.61 & 72.07 \\
 &  & w/ EchoQuant & 3.823 & 6.881 & 9.501 & 76.66 & 88.38 & 63.40 & 58.44 & 73.01 & 71.98 \\
\addlinespace[1.6pt]
 & \multirow{2}{*}{GPTQ} & -- & 4.156 & 6.788 & 9.387 & 77.70 & 89.10 & 64.08 & 59.11 & 72.93 & 72.58 \\
 &  & w/ EchoQuant & 3.823 & 6.820 & 9.425 & 77.30 & 88.76 & 64.76 & 58.82 & 71.43 & 72.21 \\
\addlinespace[1.6pt]
 & \multirow{2}{*}{LoopQuant} & -- & 4.156 & 6.777 & 9.366 & 77.74 & 89.02 & 64.59 & 58.97 & 72.38 & 72.54 \\
 &  & w/ EchoQuant & 3.823 & 6.801 & 9.401 & 77.51 & 88.76 & 64.51 & 58.68 & 72.69 & 72.43 \\
\bottomrule
\end{tabular}%
}

\end{table*}

We hold the checkpoint and loop count fixed and compare each EchoQuant schedule with full 4-bit reads in every loop. Since one anchor requires the fewest reads, we also compare this schedule with a separate 3-bit checkpoint from the same quantizer. Table~\ref{tab:downstream}a averages the changes in reads and mean accuracy over RTN, GPTQ, and LoopQuant.

With one anchor, EchoQuant reads 16.0--23.3\% fewer bits than the 4-bit baseline. Mean accuracy drops by 3.29 percentage points on \mbox{Ouro-2.6B} and less than 0.8 points on the other models. Relative to the 3-bit baseline, EchoQuant reads 1.3--10.9\% more bits and achieves higher mean accuracy in all 12 model--quantizer pairs (Table~\ref{tab:downstream-full}).

On \mbox{Dory1.0-4B}, one anchor uses just 25.6\% of the extra reads needed to move from 3 to 4 bits. The resulting 2.76-point gain in mean accuracy closes 89.5\% of the gap between the two baselines. The same share of extra reads closes 55.1\% of the gap on \mbox{Ouro-2.6B}, which also runs 4 loops. Huginn runs 32 loops, so one anchor requires only 3.9\% of the extra reads yet closes 57.7\% of the gap.

On \mbox{Inkling-2-Mini}, the 3-bit baseline already comes within 1.34 points of 4-bit accuracy. EchoQuant gains 0.56 points, closing 41.8\% of this gap with 33.9\% of the extra reads. The smaller gain may also reflect the limited scope for reuse. Experts account for most of the model's 26.4B parameters, but we reuse corrections only in attention projections because routing can change across loops.

\begin{table*}[!t]
\caption{GPU time per decoding step (ms) with a 256-token KV cache. In each row, the 4-bit reference is the faster of Marlin and Humming. OOM denotes insufficient GPU memory.}
\label{tab:decode-latency}
\centering
\small
\setlength{\tabcolsep}{2.6pt}
\setlength{\aboverulesep}{1.0pt}
\setlength{\belowrulesep}{1.0pt}
\begin{tabular*}{\textwidth}{@{\extracolsep{\fill}}llcccccccccc@{}}
\toprule
 & & & PyTorch & Marlin & \multicolumn{2}{c}{Humming} & \multicolumn{3}{c}{\textbf{EchoQuant}} & \multicolumn{2}{c}{Speedup ($k{=}1$)} \\
\cmidrule(lr){4-4}\cmidrule(lr){5-5}\cmidrule(lr){6-7}\cmidrule(lr){8-10}\cmidrule(l){11-12}
\textbf{Model} & \textbf{GPU} & \textbf{Batch} & BF16 & 4-bit & 4-bit & 3-bit & $k{=}1$ & $k{=}2$ & $k{=}3$ & vs.\ best 4-bit & vs.\ 3-bit Humming \\
\midrule
\multirow{8}{*}{Ouro-2.6B} & \multirow{4}{*}{RTX 5090} & 1 & 16.02 & 8.72 & 8.64 & 8.15 & \textbf{2.91} & 3.12 & 3.26 & $2.97\times$ & $2.80\times$ \\
 &  & 8 & 18.83 & 10.28 & 10.22 & 9.71 & \textbf{4.76} & 4.94 & 5.00 & $2.15\times$ & $2.04\times$ \\
 &  & 16 & 20.95 & 13.09 & 12.27 & 11.75 & \textbf{7.02} & 7.18 & 7.18 & $1.75\times$ & $1.67\times$ \\
 &  & 32 & 24.63 & 18.87 & 17.43 & 17.05 & \textbf{11.90} & 12.11 & 12.09 & $1.46\times$ & $1.43\times$ \\
\cmidrule(l){2-12}
 & \multirow{4}{*}{RTX PRO 6000} & 1 & 16.10 & 9.03 & 8.03 & 7.50 & \textbf{3.08} & 3.29 & 3.40 & $2.61\times$ & $2.44\times$ \\
 &  & 8 & 18.51 & 10.72 & 9.73 & 9.23 & \textbf{5.05} & 5.21 & 5.28 & $1.93\times$ & $1.83\times$ \\
 &  & 16 & 20.76 & 13.41 & 11.79 & 11.28 & \textbf{7.53} & 7.74 & 7.72 & $1.57\times$ & $1.50\times$ \\
 &  & 32 & 25.29 & 17.75 & 16.49 & 16.48 & \textbf{12.17} & 12.38 & 12.36 & $1.35\times$ & $1.35\times$ \\
\midrule
\multirow{8}{*}{Huginn} & \multirow{4}{*}{RTX 5090} & 1 & 69.11 & 21.92 & 22.55 & 18.41 & \textbf{14.58} & 14.71 & 14.86 & $1.50\times$ & $1.26\times$ \\
 &  & 8 & 78.25 & 25.31 & 25.91 & 22.26 & \textbf{17.18} & 17.31 & 17.47 & $1.47\times$ & $1.30\times$ \\
 &  & 16 & 83.04 & 29.75 & 29.73 & 26.13 & \textbf{21.75} & 21.87 & 22.00 & $1.37\times$ & $1.20\times$ \\
 &  & 32 & OOM & 40.45 & 40.39 & 39.37 & \textbf{33.58} & 33.99 & 34.21 & $1.20\times$ & $1.17\times$ \\
\cmidrule(l){2-12}
 & \multirow{4}{*}{RTX PRO 6000} & 1 & 73.97 & 22.36 & 22.73 & 18.71 & \textbf{14.74} & 14.87 & 15.03 & $1.52\times$ & $1.27\times$ \\
 &  & 8 & 78.54 & 25.73 & 26.19 & 22.28 & \textbf{18.69} & 18.79 & 18.93 & $1.38\times$ & $1.19\times$ \\
 &  & 16 & 82.87 & 30.25 & 30.11 & 26.03 & \textbf{23.12} & 23.22 & 23.35 & $1.30\times$ & $1.13\times$ \\
 &  & 32 & 92.47 & 40.52 & 41.21 & 39.70 & \textbf{38.51} & 38.73 & 38.91 & $1.05\times$ & $1.03\times$ \\
\midrule
\multirow{8}{*}{Dory1.0-4B} & \multirow{4}{*}{RTX 5090} & 1 & 13.36 & 6.40 & 6.35 & 5.79 & \textbf{2.88} & 2.98 & 3.10 & $2.20\times$ & $2.01\times$ \\
 &  & 8 & 16.03 & 7.08 & 7.00 & 6.46 & \textbf{4.02} & 4.04 & 4.08 & $1.74\times$ & $1.61\times$ \\
 &  & 16 & 16.83 & 8.20 & 7.85 & 7.30 & \textbf{5.27} & 5.30 & 5.33 & $1.49\times$ & $1.39\times$ \\
 &  & 32 & 17.92 & 10.69 & 10.01 & 9.83 & \textbf{7.63} & 7.74 & 7.85 & $1.31\times$ & $1.29\times$ \\
\cmidrule(l){2-12}
 & \multirow{4}{*}{RTX PRO 6000} & 1 & 14.22 & 6.54 & 6.28 & 5.76 & \textbf{3.09} & 3.20 & 3.28 & $2.03\times$ & $1.86\times$ \\
 &  & 8 & 15.44 & 7.13 & 6.88 & 6.37 & \textbf{4.28} & 4.33 & 4.38 & $1.61\times$ & $1.49\times$ \\
 &  & 16 & 16.38 & 8.21 & 7.71 & 7.16 & \textbf{5.56} & 5.61 & 5.66 & $1.39\times$ & $1.29\times$ \\
 &  & 32 & 18.37 & 10.32 & 9.86 & 9.63 & \textbf{8.15} & 8.24 & 8.31 & $1.21\times$ & $1.18\times$ \\
\bottomrule
\end{tabular*}

\end{table*}

With two anchors, mean accuracy stays within 0.5 percentage points of the 4-bit baseline in 10 of 12 pairs (Table~\ref{tab:downstream}b). In nine of these pairs, perplexity also differs by less than 0.5\% on both WikiText-2 and C4.

Storage alone obscures this trade-off. On Huginn, EchoQuant achieves 47.91\% mean accuracy with two anchors on the 4-bit LoopQuant checkpoint. The smaller 4-bit SqueezeLLM checkpoint scores 48.22\% but reads 4.040 bits per weight per loop. EchoQuant reads only 3.222 bits, and no other Huginn configuration in Table~\ref{tab:downstream-full} matches this accuracy within that budget. For each model, at least two schedules for the same 4-bit LoopQuant checkpoint lie on the accuracy--read Pareto frontier.

\subsection{System Evaluation}
\label{sec:system-evaluation}

We time one greedy decoding step on the GPU with 256 tokens per sequence in the KV cache. The four baselines differ only in their linear layers, which use BF16 PyTorch, 4-bit Marlin~\citep{frantar2024marlinmixedprecisionautoregressiveparallel}, or Humming~\citep{humming2026} at 3 or 4 bits (Appendix~\ref{app:timing-protocol}).

In all 24 settings, 3-bit Humming is the fastest baseline (Table~\ref{tab:decode-latency}). EchoQuant reads more bits per shared weight but decodes faster with one, two, or three anchors. With one anchor, the geometric mean speedup is $1.48\times$ over 3-bit Humming and $1.60\times$ over the faster 4-bit baseline in each row. The speedup over 3-bit Humming peaks at $2.80\times$ for \mbox{Ouro-2.6B} on the \mbox{RTX 5090} at batch size~1.

To isolate the effect of the read schedule, we also time EchoQuant with full 4-bit reads. In this \mbox{Ouro-2.6B} setting, one anchor cuts latency from 3.40 to 2.91\,ms, a $1.17\times$ speedup (Appendix~\ref{app:system-control}). At batch size~1, latency reductions on both GPUs track the estimated savings in bytes read from weights, the KV cache, and cached anchor inputs and outputs (Table~\ref{tab:read-storage}b). Huginn has the largest drop in bytes read (21.5\%). On the \mbox{RTX PRO 6000}, it takes 18.71\,ms with 3-bit Humming, 18.67\,ms with full reads in EchoQuant, and 14.74\,ms with one anchor ($1.27\times$). As more sequences share each weight read, the speedup over full reads falls from $1.08$--$1.27\times$ at batch size~1 to $1.01$--$1.06\times$ at batch size~32 across the six model--GPU pairs.

\begin{table}[!t]
\caption{Percentages are relative to full 4-bit reads in EchoQuant. We estimate bytes read and measure latency.}
\label{tab:read-storage}
\centering
\small
\renewcommand{\arraystretch}{1.18}
\setlength{\tabcolsep}{1.6pt}
\setlength{\aboverulesep}{1pt}
\setlength{\belowrulesep}{1pt}
\begin{tabular*}{\columnwidth}{@{\extracolsep{\fill}}lccccc@{}}
\toprule
\multicolumn{6}{c}{\textbf{(a) Shared weight reads and storage}} \\
\midrule
 & \multicolumn{3}{c}{Weight reads (\%)} & Weights & Anchor cache \\
\cmidrule(lr){2-4}
\textbf{Model} & $k{=}1$ & $k{=}2$ & $k{=}3$ & (GB) & (MB/seq.) \\
\midrule
Ouro-2.6B & 82.0 & 88.0 & 94.0 & 1.28 & 3.19 \\
Huginn & 76.7 & 77.5 & 78.2 & 0.85 & 0.80 \\
Dory1.0-4B & 82.0 & 88.0 & 94.0 & 0.95 & 1.84 \\
Inkling-2-Mini & 84.0 & 92.0 & -- & 6.52 & 0.39 \\
\end{tabular*}\par
\begin{tabular*}{\columnwidth}{@{\extracolsep{\fill}}lccc@{}}
\midrule
\multicolumn{4}{c}{\textbf{(b) Reductions per step with one anchor at batch size 1}} \\
\midrule
 & & \multicolumn{2}{c}{Decoding latency} \\
\cmidrule(l){3-4}
\textbf{Model} & Bytes read & RTX 5090 & RTX PRO 6000 \\
\midrule
Huginn & 21.5\% & 19.3\% & 21.0\% \\
Ouro-2.6B & 16.1\% & 14.4\% & 12.5\% \\
Dory1.0-4B & 12.9\% & 9.7\% & 7.5\% \\
\bottomrule
\end{tabular*}

\end{table}

\begin{table*}[!t]
\caption{Ablations at fixed weight reads. Panels (a--c) use RTN with one anchor and (d,e) use \mbox{Ouro-2.6B}. Wiki2 and C4 report perplexity. Avg.\ is mean accuracy (\%) and Stored is in bits per shared weight.}
\label{tab:ablation}
\centering
\small
\setlength{\tabcolsep}{2.4pt}
\setlength{\aboverulesep}{1pt}
\setlength{\belowrulesep}{1pt}
\begin{tabular*}{\textwidth}{@{\extracolsep{\fill}}lcccccccccc@{}}
\toprule
 & & \multicolumn{3}{c}{\textbf{(a) Selected loop, no reuse}} & \multicolumn{3}{c}{\textbf{(b) Loop 1 with reuse}} & \multicolumn{3}{c}{\textbf{(c) EchoQuant (selected loop)}} \\
\cmidrule(lr){3-5}\cmidrule(lr){6-8}\cmidrule(l){9-11}
\textbf{Model} & Selected loop & Wiki2 $\downarrow$ & C4 $\downarrow$ & Avg.\ $\uparrow$ & Wiki2 $\downarrow$ & C4 $\downarrow$ & Avg.\ $\uparrow$ & Wiki2 $\downarrow$ & C4 $\downarrow$ & Avg.\ $\uparrow$ \\
\midrule
Ouro-2.6B & 3 & 12.000 & 15.669 & 58.41 & 11.599 & 14.787 & 58.98 & \textbf{9.963} & \textbf{13.370} & \textbf{61.71} \\
Huginn & 16 & 11.564 & 14.305 & 45.07 & 11.411 & 14.127 & 44.42 & \textbf{10.061} & \textbf{12.720} & \textbf{46.50} \\
Dory1.0-4B & 2 & 16.140 & 19.422 & 52.35 & 12.429 & 14.814 & 58.82 & \textbf{11.570} & \textbf{13.906} & \textbf{60.54} \\
Inkling-2-Mini & 2 & 6.983 & 9.643 & 71.01 & 6.966 & 9.603 & \textbf{71.36} & \textbf{6.935} & \textbf{9.580} & 71.23 \\
\bottomrule
\end{tabular*}

\smallskip
\begin{minipage}[t]{0.477\textwidth}
\begin{tabular*}{\linewidth}{@{\extracolsep{\fill}}lccc@{}}
\toprule
\multicolumn{4}{c}{\textbf{(d) Layer-wise reuse with RTN, anchors 1 and 3}} \\
\midrule
\textbf{Layers that reuse} & Wiki2 $\downarrow$ & C4 $\downarrow$ & Avg.\ $\uparrow$ \\
\midrule
None & 11.369 & 14.463 & 60.59 \\
All & 17.358 & 22.488 & 52.55 \\
Selected (EchoQuant) & \textbf{8.936} & \textbf{11.814} & \textbf{64.53} \\
\bottomrule
\end{tabular*}
\end{minipage}\hfill
\begin{minipage}[t]{0.503\textwidth}
\begin{tabular*}{\linewidth}{@{\extracolsep{\fill}}lcccc@{}}
\toprule
\multicolumn{5}{c}{\textbf{(e) LoopQuant at 3.662 bits read per weight per loop}} \\
\midrule
\textbf{Method} & Stored & Wiki2 $\downarrow$ & C4 $\downarrow$ & Avg.\ $\uparrow$ \\
\midrule
Static mixed precision & 3.663 & 8.321 & 11.350 & 64.99 \\
EchoQuant w/o reuse & 4.164 & 8.238 & 11.246 & 64.22 \\
EchoQuant & 4.164 & \textbf{7.989} & \textbf{10.946} & \textbf{66.00} \\
\bottomrule
\end{tabular*}
\end{minipage}
\end{table*}

On \mbox{Ouro-2.6B}, a second anchor raises shared weight reads from 82\% to 88\% of full reads (Table~\ref{tab:read-storage}a) and adds 0.21\,ms per step on the \mbox{RTX 5090} at batch size~1. In PyTorch, mean accuracy on the RTN checkpoint rises from 61.71\% to 64.53\% (Table~\ref{tab:downstream-full}). Both schedules store the same weights and cache only the latest anchor's inputs and outputs.

\subsection{Ablation Study}
\label{sec:ablation}

\paragraph{Effect of Reuse.}
With the anchors and read budget fixed, reuse improves mean accuracy in all 11 RTN schedules. Gains range from 0.22 to 8.30 percentage points, with a median of 2.58 (Tables~\ref{tab:downstream-full} and~\ref{tab:abl-components}). Since the best anchors may change, we recalibrate without reuse for all 22 combinations of model, quantizer (RTN or GPTQ), and anchor count. EchoQuant still yields lower perplexity in 37 of 44 comparisons across WikiText-2 and C4, including all 16 with one anchor (Table~\ref{tab:abl-positions}). Recalibration narrows the gap on \mbox{Dory1.0-4B} with RTN. For a single anchor in loop~2, disabling reuse raises WikiText-2 perplexity from 11.570 to 16.140 (Table~\ref{tab:ablation}a,c). After recalibration, the anchor moves to loop~4 and perplexity falls to 11.703.

\paragraph{Anchor Selection.}
Without reuse, calibration selects the last loop in all eight single-anchor settings. With reuse, an anchor in loop~1 could benefit every later loop. Yet EchoQuant selects an intermediate loop on all four RTN models, yielding lower perplexity than loop~1 on both datasets (Table~\ref{tab:ablation}b,c). Mean accuracy rises on three models and falls by 0.13 percentage points on \mbox{Inkling-2-Mini}. For \mbox{Ouro-2.6B} and \mbox{Dory1.0-4B}, the selected loops (3 and 2, respectively) minimize perplexity on both datasets (Table~\ref{tab:abl-single}). For two or three anchors, we apply the same reuse test to evenly spaced anchors ending at the last loop. Calibrated anchors yield lower perplexity in 16 of 28 comparisons, tie in 4, and yield higher perplexity in 8 (Table~\ref{tab:abl-positions}).

\paragraph{Layer-Wise Reuse.}
Every eligible layer passes the reuse test in 27 of the 33 schedules in Table~\ref{tab:downstream-full}. The remaining six use two anchors on \mbox{Ouro-2.6B} or \mbox{Inkling-2-Mini}. With RTN, calibration selects loops~1 and~3 for both models. On \mbox{Inkling-2-Mini}, mean accuracy is 71.90\% with reuse in every eligible layer and 71.98\% with selective reuse (Tables~\ref{tab:downstream-full} and~\ref{tab:abl-components}). On \mbox{Ouro-2.6B}, however, reusing every correction reduces mean accuracy from 60.59\% without reuse to 52.55\%. The test rejects corrections in 39 of the 336 linear layers in loop~2, raising mean accuracy to 64.53\% (Table~\ref{tab:ablation}d).

\paragraph{Static Mixed Precision.}
On \mbox{Ouro-2.6B} with LoopQuant, static mixed precision assigns each matrix 3 or 4 bits for all loops. It stores 3.413--3.913 bits per weight compared with 4.164 for EchoQuant. At all three matched read budgets, EchoQuant lowers perplexity on both datasets and improves mean accuracy by 0.62--1.01 percentage points (Table~\ref{tab:abl-static}). MMLU accounts for over half the gain at each budget. At 3.662 bits read per weight per loop, reuse raises mean accuracy from 64.22\% to 66.00\% at fixed anchor positions, surpassing the static baseline of 64.99\% (Table~\ref{tab:ablation}e).

\section{Discussion}
Our comparisons hold the loop count fixed. In preliminary runs with early exit, however, quantization sometimes increased the average number of loops per token. These extra loops can offset some of the savings from reading fewer bits per loop. They also affect which anchors a token reaches and how often it can reuse their corrections.

To meet an average read budget per token, we could jointly calibrate anchor positions and the exit threshold. If storage is also limited, static mixed precision could determine which matrices to store at 4 bits. EchoQuant could then choose when to read all 4 bits.

\section{Conclusion}
In a looped Transformer, a bit can be worth storing even if only a few loops need to read it. EchoQuant selects when to read the lowest bits and which layers can reuse the resulting corrections. Compared with full 4-bit reads, two anchors reduce shared weight reads by 13.7\% on average at a cost of 0.33 percentage points in mean accuracy. With one anchor, EchoQuant decodes up to $2.80\times$ as fast as 3-bit Humming. Even with the loop count fixed, a single 4-bit checkpoint can occupy several points on the Pareto frontier of accuracy versus weight reads. Model size alone hides this trade-off.




\bibliography{reference}
\bibliographystyle{icml2027}

\newpage
\appendix
\onecolumn
\section{Method Detail}
\subsection{Observation}
\label{app:reuse-error}

For Figure~\ref{fig:motivation}, we use 4-bit round-to-nearest quantization. With scale $s$ and zero point $z$, a quantized integer $q$ gives
\[
  s(q-z)=s(2m+\tfrac12-z)+s(\ell-\tfrac12),
\]
where $m=\lfloor q/2\rfloor$ encodes the upper 3 bits and $\ell=q-2m$ is the LSB.

For Figure~\ref{fig:motivation}a--b, we collect token-aligned inputs $X^{(t)}$ from the unquantized model. The 4-bit output is $y_t=\widetilde W X^{(t)}$. Replacing $c_t$ with $c_{t-1}$ gives $\widehat y_t=\widetilde W_{\rm hi}X^{(t)}+c_{t-1}$, so $y_t-\widehat y_t=c_t-c_{t-1}$. Thus,
\begin{equation}
  \frac{\|y_t-\widehat y_t\|_F^2}{\|y_t\|_F^2}
  =\frac{\|c_t-c_{t-1}\|_F^2}{\|y_t\|_F^2}
  =(1-S_t)\frac{\|c_t\|_F^2}{\|y_t\|_F^2},
  \label{eq:reuse-error}
\end{equation}
where $S_t=1-\|c_t-c_{t-1}\|_F^2/\|c_t\|_F^2$ is the similarity in Figure~\ref{fig:motivation}a. We report medians across layers for each dataset. For Inkling-2-Mini~\citep{thinkingmachines2026inkling2mini}, we include only attention projections.

\subsection{Algorithm}
\label{app:eq-algorithm}

We estimate $\rho_{a,t}$ on 16 calibration windows (64--79), summing squared errors over tokens before taking the ratio. To guard against sampling variation near~1, we also require the 97.5th percentile of $\rho_{a,t}$ across 2,000 bootstrap resamples of these windows (seed~0) to fall below~1. This check changed only 1 of the 9,737 reuse decisions in our main experiments.

For Equation~\eqref{eq:anchor-search}, we score all anchor sets on windows 32--63 (first 2,047 positions per window), with one exception. For Huginn~\citep{geiping2025scalingtesttimecomputelatent} with $k=3$, we use beam search (width 8) on windows 16--23 and score only the three finalists on windows 32--63.

\subsection{System Design}
\label{app:eq-system}

Each $16\times128$ weight tile stores 768 bytes for the upper 3 bits, 256 for the LSBs, and 40 for the FP16 scales and 4-bit zero points. Anchors read 1,064 bytes per tile and other loops read 808. The kernel prefetches the next tile while processing the current one. On \mbox{Ouro-2.6B}, we fuse the operations of each loop into a single kernel launch.

For accuracy evaluation, we add the two BF16 products in Equation~\eqref{eq:reuse-output} in FP32. The kernel uses Equation~\eqref{eq:anchor-update} with BF16 anchor inputs and outputs.

\section{Evaluation Protocol}
\label{app:eval-protocol}
\subsection{Baseline}

\paragraph{Common setup.}
For each baseline, we quantize the shared linear layers independently at 3 and 4 bits. All uniform quantizers use groups of 128 weights. Quantized layers outside the shared block use 4 bits in both settings. Activations and the KV cache remain in BF16. On Inkling-2-Mini~\citep{thinkingmachines2026inkling2mini}, only attention projections reuse corrections. Experts read 4 bits at anchors and 3 bits elsewhere.

For each model, we draw 2,048 calibration windows of 2,048 tokens each from the training splits of WikiText-2, C4, and RedPajama using the ParoQuant~\citep{liang2026paroquantpairwiserotationquantization} sampler (seed~0, zero-based window indices).

\paragraph{RTN.}
We round each weight to the nearest grid point, with one grid per group of 128 weights in each output row.

\paragraph{GPTQ.}
We run GPTQ~\citep{frantar2023gptqaccurateposttrainingquantization} layer by layer with 128-column blocks, damping of 0.01, and activation ordering disabled. For each shared layer, we estimate the Hessian from its inputs in the first loop.

\paragraph{LoopQuant.}
We extend weight-only LoopQuant~\citep{zhao2026loopquantaccurateefficientposttraining} to 3 bits. At both bit widths, we estimate the Hessian from all loops. On Inkling-2-Mini, we use GPTQ for the experts. EchoQuant splits the weights in the rotated basis and applies the current loop's gain and bias after reuse. This gain scales both errors in Equation~\eqref{eq:reuse-ratio} before we take their norms.

\paragraph{SqueezeLLM (dense).}
We use the dense component of SqueezeLLM~\citep{kim2024squeezellmdenseandsparsequantization} with 8 centroids for 3-bit weights and 16 for 4-bit weights.

\subsection{Downstream Task}
\label{app:downstream-protocol}

We run lm-eval~0.4.13~\citep{eval-harness} on the full evaluation split of each multiple-choice task using the default zero-shot settings without a chat template. We report the unweighted mean of the five task accuracies (\texttt{acc}). For Huginn, the seed for the initial recurrent state depends only on the input length.

For reasoning on Dory1.0-4B, we select the anchor count that maximizes mean multiple-choice accuracy for each quantizer. EvalScope~1.16.0~\citep{evalscope_2024} provides the prompts and scores the responses generated by vLLM~0.36.0~\citep{kwon2023efficientmemorymanagementlarge}. We sample one response per question for each of three seeds (0, 1, and 2) at temperature~1.0 with top-$p$ sampling ($p=0.95$) and a limit of 65,536 generated tokens. For each task, we average pass@1 over the three seeds.

Our implementation follows GPTQ in evaluating perplexity on WikiText-2 and C4 in 2,048-token windows. For each dataset, we exponentiate the mean negative log-likelihood per token across all windows. For SqueezeLLM (dense) on Ouro-2.6B, we average perplexity over three $k$-means seeds.

\subsection{System Evaluation}
\label{app:timing-protocol}

We time one greedy decoding step on the GPU, from embedding lookup to token selection, with 256 tokens per sequence in the KV cache. The four baselines use identical code outside the linear layers. We report the median of 12 measurements after warm-up.

\section{Additional Experiment}
\subsection{Downstream Task}
\label{app:downstream-results}

Table~\ref{tab:reasoning} reports reasoning results for \mbox{Dory1.0-4B}. With 3-bit GPTQ, 131 of 180 AIME responses and 122 of 594 GPQA-Diamond responses reached the 65,536-token limit.

\begin{table}[!htbp]
\caption{Reasoning on \mbox{Dory1.0-4B}. We average pass@1 over three seeds and select $k$ using multiple-choice accuracy (Appendix~\ref{app:downstream-protocol}).}
\label{tab:reasoning}
\centering
\small
\setlength{\tabcolsep}{8.5pt}
\begin{tabular*}{\linewidth}{@{\extracolsep{\fill}}lccc|cc|ccc@{}}
\toprule
 & & & & \multicolumn{2}{c}{Bits/weight} & \multicolumn{3}{c}{Pass@1 (\%) $\uparrow$} \\
\cmidrule(lr){5-6}\cmidrule(l){7-9}
\textbf{Quantizer} & \textbf{W Bits} & \textbf{Setting} & $k$ & Stored & Read & GPQA-Diamond & AIME 2025 & AIME 2026 \\
\midrule
BF16 & -- & -- & -- & 16.000 & 16.000 & 73.23 & 92.22 & 93.33 \\
\midrule
\multirow{3}{*}{RTN} & 3 & -- & -- & 3.148 & 3.148 & 26.77 & 1.11 & 0.00 \\
 & \multirow{2}{*}{4} & w/ EchoQuant & 2 & \multirow{2}{*}{4.156} & 3.656 & 58.59 & 64.44 & 62.22 \\
 & & -- & -- & & 4.156 & 58.92 & 66.67 & 58.89 \\
\midrule
\multirow{3}{*}{GPTQ} & 3 & -- & -- & 3.148 & 3.148 & 34.34 & 2.22 & 3.33 \\
 & \multirow{2}{*}{4} & w/ EchoQuant & 3 & \multirow{2}{*}{4.156} & 3.906 & 69.70 & 73.33 & 76.67 \\
 & & -- & -- & & 4.156 & 66.67 & 76.67 & 80.00 \\
\midrule
\multirow{3}{*}{LoopQuant} & 3 & -- & -- & 3.154 & 3.153 & 55.72 & 56.67 & 61.11 \\
 & \multirow{2}{*}{4} & w/ EchoQuant & 3 & \multirow{2}{*}{4.162} & 3.911 & 69.70 & 83.33 & 93.33 \\
 & & -- & -- & & 4.161 & 69.70 & 92.22 & 93.33 \\
\midrule
\multirow{2}{*}{SqueezeLLM} & 3 & -- & -- & 3.041 & 3.041 & 54.88 & 47.78 & 41.11 \\
 & 4 & -- & -- & 4.083 & 4.083 & 68.86 & 85.56 & 96.67 \\
\bottomrule
\end{tabular*}
\end{table}

Table~\ref{tab:downstream-full} reports bits stored per shared weight and bits read per active shared weight per loop, including quantization metadata. For the Inkling-2-Mini BF16 reference, we cast the released NVFP4 expert weights to BF16.

\begin{table}[!p]
\caption{Perplexity and accuracy (\%) across read budgets. $k$ denotes the number of anchors.}
\label{tab:downstream-full}
\centering
\fontsize{8}{8.6}\selectfont
\setlength{\tabcolsep}{4.13pt}
\setlength{\aboverulesep}{0.5pt}
\setlength{\belowrulesep}{0.5pt}
\resizebox{\linewidth}{!}{%
\begin{tabular}{@{}llccc|cc|cc|cccccc@{}}
\toprule
 & & & & & \multicolumn{2}{c}{Bits/weight} & \multicolumn{2}{c}{PPL $\downarrow$} & \multicolumn{6}{c}{Accuracy (\%) $\uparrow$} \\
\cmidrule(lr){6-7}\cmidrule(lr){8-9}\cmidrule(l){10-15}
\makebox[6.2em][l]{\textbf{Model}} & \textbf{Quantizer} & \textbf{W Bits} & \textbf{Setting} & $k$ & Stored & Read & Wiki2 & C4 & MMLU & ARC-E & ARC-C & Hella & Wino & \textbf{Avg.} \\
\midrule
\multirow{18}{*}{Ouro-2.6B} & BF16 & -- & -- & -- & 16.000 & 16.000 & 7.610 & 10.474 & 73.69 & 83.25 & 55.97 & 57.61 & 68.82 & 67.87 \\
\cmidrule{2-15}
 & \multirow{5}{*}{RTN} & 3 & -- & -- & 3.148 & 3.148 & 14.146 & 17.072 & 53.42 & 75.55 & 44.80 & 46.57 & 63.22 & 56.71 \\
 &  & \multirow{4}{*}{4} & \multirow{3}{*}{w/ EchoQuant} & 1 & \multirow{4}{*}{4.156} & 3.406 & 9.963 & 13.370 & 61.27 & 80.09 & 50.00 & 53.66 & 63.54 & 61.71 \\
 &  &  &  & 2 &  & 3.656 & 8.936 & 11.814 & 66.86 & 81.14 & 52.05 & 54.86 & 67.72 & 64.53 \\
 &  &  &  & 3 &  & 3.906 & 8.775 & 11.638 & 69.24 & 81.36 & 52.99 & 55.71 & 67.96 & 65.45 \\
 &  &  & -- & -- &  & 4.156 & 8.609 & 11.501 & 69.42 & 81.52 & 53.50 & 55.83 & 67.88 & 65.63 \\
\cmidrule{2-15}
 & \multirow{5}{*}{GPTQ} & 3 & -- & -- & 3.148 & 3.148 & 12.193 & 15.314 & 52.69 & 74.66 & 42.41 & 48.34 & 62.67 & 56.15 \\
 &  & \multirow{4}{*}{4} & \multirow{3}{*}{w/ EchoQuant} & 1 & \multirow{4}{*}{4.156} & 3.406 & 9.794 & 13.118 & 61.76 & 81.23 & 50.77 & 54.35 & 64.72 & 62.57 \\
 &  &  &  & 2 &  & 3.656 & 8.716 & 11.616 & 66.93 & 81.69 & 51.96 & 54.75 & 68.27 & 64.72 \\
 &  &  &  & 3 &  & 3.906 & 8.575 & 11.432 & 69.72 & 81.78 & 52.65 & 55.74 & 68.82 & 65.74 \\
 &  &  & -- & -- &  & 4.156 & 8.450 & 11.334 & 70.00 & 82.58 & 53.75 & 55.79 & 69.38 & 66.30 \\
\cmidrule{2-15}
 & \multirow{5}{*}{LoopQuant} & 3 & -- & -- & 3.156 & 3.154 & 8.803 & 11.950 & 61.62 & 81.78 & 52.30 & 54.17 & 67.56 & 63.49 \\
 &  & \multirow{4}{*}{4} & \multirow{3}{*}{w/ EchoQuant} & 1 & \multirow{4}{*}{4.164} & 3.412 & 8.290 & 11.318 & 65.58 & 80.81 & 52.30 & 55.41 & 66.85 & 64.19 \\
 &  &  &  & 2 &  & 3.662 & 7.989 & 10.946 & 69.76 & 81.69 & 53.33 & 56.23 & 68.98 & 66.00 \\
 &  &  &  & 3 &  & 3.912 & 7.905 & 10.847 & 69.50 & 81.99 & 53.16 & 56.59 & 68.03 & 65.85 \\
 &  &  & -- & -- &  & 4.162 & 7.864 & 10.809 & 70.32 & 82.45 & 52.90 & 56.93 & 69.46 & 66.41 \\
\cmidrule{2-15}
 & \multirow{2}{*}{SqueezeLLM} & 3 & -- & -- & 3.054 & 3.054 & 9.934 & 12.881 & 60.79 & 79.46 & 48.04 & 50.56 & 66.77 & 61.12 \\
 &  & 4 & -- & -- & 4.107 & 4.107 & 7.989 & 10.883 & 71.71 & 82.03 & 55.29 & 56.18 & 70.09 & 67.06 \\
\midrule
\multirow{18}{*}{Huginn} & BF16 & -- & -- & -- & 16.000 & 16.000 & 9.366 & 12.006 & 30.86 & 68.90 & 35.07 & 49.65 & 61.17 & 49.13 \\
\cmidrule{2-15}
 & \multirow{5}{*}{RTN} & 3 & -- & -- & 3.150 & 3.150 & 11.723 & 14.474 & 26.64 & 62.88 & 31.14 & 44.55 & 58.17 & 44.68 \\
 &  & \multirow{4}{*}{4} & \multirow{3}{*}{w/ EchoQuant} & 1 & \multirow{4}{*}{4.158} & 3.190 & 10.061 & 12.720 & 23.99 & 68.06 & 32.34 & 47.74 & 60.38 & 46.50 \\
 &  &  &  & 2 &  & 3.221 & 9.895 & 12.568 & 26.65 & 69.23 & 33.11 & 48.18 & 60.77 & 47.59 \\
 &  &  &  & 3 &  & 3.252 & 9.865 & 12.534 & 26.16 & 69.28 & 33.70 & 48.37 & 60.46 & 47.59 \\
 &  &  & -- & -- &  & 4.158 & 9.854 & 12.529 & 26.11 & 68.86 & 33.02 & 48.43 & 59.75 & 47.23 \\
\cmidrule{2-15}
 & \multirow{5}{*}{GPTQ} & 3 & -- & -- & 3.150 & 3.150 & 10.780 & 13.508 & 26.51 & 66.88 & 32.08 & 46.35 & 59.98 & 46.36 \\
 &  & \multirow{4}{*}{4} & \multirow{3}{*}{w/ EchoQuant} & 1 & \multirow{4}{*}{4.158} & 3.190 & 9.914 & 12.570 & 24.19 & 67.97 & 33.19 & 48.12 & 60.38 & 46.77 \\
 &  &  &  & 2 &  & 3.221 & 9.763 & 12.409 & 27.82 & 68.52 & 32.68 & 48.69 & 59.43 & 47.43 \\
 &  &  &  & 3 &  & 3.252 & 9.736 & 12.384 & 27.11 & 68.60 & 33.11 & 48.70 & 60.06 & 47.52 \\
 &  &  & -- & -- &  & 4.158 & 9.730 & 12.372 & 27.25 & 68.64 & 32.85 & 48.72 & 59.75 & 47.44 \\
\cmidrule{2-15}
 & \multirow{5}{*}{LoopQuant} & 3 & -- & -- & 3.157 & 3.152 & 9.941 & 12.752 & 28.61 & 67.51 & 33.79 & 47.93 & 59.27 & 47.42 \\
 &  & \multirow{4}{*}{4} & \multirow{3}{*}{w/ EchoQuant} & 1 & \multirow{4}{*}{4.165} & 3.191 & 9.611 & 12.302 & 27.92 & 68.98 & 32.85 & 48.95 & 59.75 & 47.69 \\
 &  &  &  & 2 &  & 3.222 & 9.517 & 12.196 & 27.48 & 69.53 & 32.85 & 49.22 & 60.46 & 47.91 \\
 &  &  &  & 3 &  & 3.254 & 9.503 & 12.178 & 28.12 & 69.07 & 32.85 & 49.32 & 60.77 & 48.03 \\
 &  &  & -- & -- &  & 4.160 & 9.502 & 12.171 & 28.46 & 68.90 & 33.19 & 49.13 & 60.93 & 48.12 \\
\cmidrule{2-15}
 & \multirow{2}{*}{SqueezeLLM} & 3 & -- & -- & 3.020 & 3.020 & 11.185 & 14.037 & 27.08 & 64.02 & 30.63 & 43.94 & 58.17 & 44.77 \\
 &  & 4 & -- & -- & 4.040 & 4.040 & 9.749 & 12.394 & 31.85 & 68.31 & 33.11 & 48.17 & 59.67 & 48.22 \\
\midrule
\multirow{18}{*}{Dory1.0-4B} & BF16 & -- & -- & -- & 16.000 & 16.000 & 10.308 & 12.773 & 66.26 & 77.44 & 48.81 & 55.38 & 68.75 & 63.33 \\
\cmidrule{2-15}
 & \multirow{5}{*}{RTN} & 3 & -- & -- & 3.148 & 3.148 & 15.396 & 17.131 & 53.15 & 73.48 & 43.43 & 51.14 & 62.67 & 56.77 \\
 &  & \multirow{4}{*}{4} & \multirow{3}{*}{w/ EchoQuant} & 1 & \multirow{4}{*}{4.156} & 3.406 & 11.570 & 13.906 & 62.11 & 74.45 & 45.14 & 53.53 & 67.48 & 60.54 \\
 &  &  &  & 2 &  & 3.656 & 11.619 & 13.847 & 62.57 & 74.79 & 45.48 & 53.79 & 68.27 & 60.98 \\
 &  &  &  & 3 &  & 3.906 & 11.605 & 13.870 & 62.84 & 74.83 & 45.48 & 53.79 & 67.64 & 60.92 \\
 &  &  & -- & -- &  & 4.156 & 11.606 & 13.879 & 62.66 & 75.25 & 45.65 & 53.85 & 67.96 & 61.07 \\
\cmidrule{2-15}
 & \multirow{5}{*}{GPTQ} & 3 & -- & -- & 3.148 & 3.148 & 11.258 & 13.823 & 60.15 & 74.28 & 41.64 & 52.73 & 65.82 & 58.92 \\
 &  & \multirow{4}{*}{4} & \multirow{3}{*}{w/ EchoQuant} & 1 & \multirow{4}{*}{4.156} & 3.406 & 10.651 & 13.192 & 64.34 & 76.09 & 45.05 & 54.37 & 68.11 & 61.59 \\
 &  &  &  & 2 &  & 3.656 & 10.701 & 13.150 & 64.61 & 75.84 & 45.48 & 54.61 & 68.03 & 61.71 \\
 &  &  &  & 3 &  & 3.906 & 10.683 & 13.149 & 64.80 & 75.97 & 45.99 & 54.63 & 68.19 & 61.92 \\
 &  &  & -- & -- &  & 4.156 & 10.686 & 13.151 & 64.78 & 75.84 & 45.82 & 54.59 & 68.19 & 61.84 \\
\cmidrule{2-15}
 & \multirow{5}{*}{LoopQuant} & 3 & -- & -- & 3.154 & 3.153 & 10.227 & 13.117 & 60.63 & 75.80 & 45.65 & 53.83 & 67.17 & 60.62 \\
 &  & \multirow{4}{*}{4} & \multirow{3}{*}{w/ EchoQuant} & 1 & \multirow{4}{*}{4.162} & 3.411 & 10.352 & 12.961 & 65.66 & 76.52 & 46.59 & 54.66 & 68.82 & 62.45 \\
 &  &  &  & 2 &  & 3.661 & 10.363 & 12.916 & 65.28 & 76.43 & 46.84 & 54.77 & 68.90 & 62.45 \\
 &  &  &  & 3 &  & 3.911 & 10.342 & 12.906 & 65.34 & 77.10 & 47.70 & 54.88 & 69.14 & 62.83 \\
 &  &  & -- & -- &  & 4.161 & 10.339 & 12.910 & 65.33 & 76.56 & 47.10 & 54.98 & 69.22 & 62.64 \\
\cmidrule{2-15}
 & \multirow{2}{*}{SqueezeLLM} & 3 & -- & -- & 3.041 & 3.041 & 11.225 & 13.904 & 60.06 & 76.73 & 46.76 & 51.41 & 67.80 & 60.55 \\
 &  & 4 & -- & -- & 4.083 & 4.083 & 10.656 & 13.127 & 64.36 & 78.58 & 48.89 & 54.30 & 68.98 & 63.02 \\
\midrule
\multirow{15}{*}{Inkling-2-Mini} & BF16 & -- & -- & -- & 16.000 & 16.000 & 6.727 & 9.310 & 78.43 & 89.27 & 64.59 & 59.41 & 71.90 & 72.72 \\
\cmidrule{2-15}
 & \multirow{4}{*}{RTN} & 3 & -- & -- & 3.148 & 3.148 & 7.187 & 9.889 & 74.23 & 87.67 & 62.88 & 57.31 & 69.14 & 70.25 \\
 &  & \multirow{3}{*}{4} & \multirow{2}{*}{w/ EchoQuant} & 1 & \multirow{3}{*}{4.156} & 3.490 & 6.935 & 9.580 & 76.51 & 88.05 & 62.29 & 58.18 & 71.11 & 71.23 \\
 &  &  &  & 2 &  & 3.823 & 6.881 & 9.501 & 76.66 & 88.38 & 63.40 & 58.44 & 73.01 & 71.98 \\
 &  &  & -- & -- &  & 4.156 & 6.849 & 9.459 & 77.61 & 88.43 & 63.05 & 58.64 & 72.61 & 72.07 \\
\cmidrule{2-15}
 & \multirow{4}{*}{GPTQ} & 3 & -- & -- & 3.148 & 3.148 & 6.934 & 9.576 & 75.82 & 87.75 & 62.88 & 57.94 & 71.98 & 71.28 \\
 &  & \multirow{3}{*}{4} & \multirow{2}{*}{w/ EchoQuant} & 1 & \multirow{3}{*}{4.156} & 3.490 & 6.873 & 9.497 & 76.71 & 88.68 & 63.91 & 58.44 & 70.80 & 71.71 \\
 &  &  &  & 2 &  & 3.823 & 6.820 & 9.425 & 77.30 & 88.76 & 64.76 & 58.82 & 71.43 & 72.21 \\
 &  &  & -- & -- &  & 4.156 & 6.788 & 9.387 & 77.70 & 89.10 & 64.08 & 59.11 & 72.93 & 72.58 \\
\cmidrule{2-15}
 & \multirow{4}{*}{LoopQuant} & 3 & -- & -- & 3.149 & 3.149 & 6.868 & 9.501 & 76.24 & 88.05 & 63.48 & 57.90 & 72.53 & 71.64 \\
 &  & \multirow{3}{*}{4} & \multirow{2}{*}{w/ EchoQuant} & 1 & \multirow{3}{*}{4.157} & 3.490 & 6.858 & 9.463 & 76.51 & 88.38 & 64.25 & 58.33 & 72.06 & 71.91 \\
 &  &  &  & 2 &  & 3.823 & 6.801 & 9.401 & 77.51 & 88.76 & 64.51 & 58.68 & 72.69 & 72.43 \\
 &  &  & -- & -- &  & 4.156 & 6.777 & 9.366 & 77.74 & 89.02 & 64.59 & 58.97 & 72.38 & 72.54 \\
\cmidrule{2-15}
 & \multirow{2}{*}{SqueezeLLM} & 3 & -- & -- & 3.074 & 3.074 & 7.096 & 9.756 & 75.42 & 87.92 & 63.40 & 56.83 & 70.64 & 70.84 \\
 &  & 4 & -- & -- & 4.147 & 4.147 & 6.836 & 9.438 & 77.52 & 88.93 & 64.93 & 58.66 & 72.77 & 72.56 \\
\bottomrule
\end{tabular}%
}

\end{table}

\subsection{Ablation Study}
\label{app:ablation}

The layer-wise test rejects corrections in 6 of the 33 schedules in Table~\ref{tab:downstream-full}, all with two anchors on \mbox{Ouro-2.6B} or \mbox{Inkling-2-Mini}. Table~\ref{tab:abl-components} gives the per-task results for the ablations.

\begin{table}[htbp]
\caption{Additional results at fixed anchor positions. With no anchor, every loop reads only the upper 3 bits. All and Selective refer to reuse in all eligible layers and reuse according to Equation~\eqref{eq:reuse-ratio}, respectively.}
\label{tab:abl-components}
\centering
\small
\setlength{\tabcolsep}{2.2pt}
\setlength{\aboverulesep}{1pt}
\setlength{\belowrulesep}{1pt}
\begin{tabular*}{\linewidth}{@{\extracolsep{\fill}}llclcccccccc@{}}
\toprule
 & & & & \multicolumn{2}{c}{PPL $\downarrow$} & \multicolumn{6}{c}{Accuracy (\%) $\uparrow$} \\
\cmidrule(lr){5-6}\cmidrule(l){7-12}
\textbf{Model} & Quantizer & Anchors & Reuse & Wiki2 & C4 & MMLU & ARC-E & ARC-C & Hella & Wino & \textbf{Avg.} \\
\midrule
\multirow{7}{*}{Ouro-2.6B} & \multirow{7}{*}{RTN} & -- & None & 13.881 & 17.980 & 47.90 & 74.79 & 45.22 & 47.87 & 58.56 & 54.87 \\
 &  & 1 & All & 899.932 & 637.914 & 32.23 & 41.41 & 31.06 & 36.86 & 55.72 & 39.46 \\
 &  & 1 & Selective & 11.599 & 14.787 & 56.76 & 76.14 & 45.73 & 50.76 & 65.51 & 58.98 \\
 &  & 1, 3 & All & 17.358 & 22.488 & 42.82 & 71.38 & 41.64 & 46.16 & 60.77 & 52.55 \\
 &  & 3 & None & 12.000 & 15.669 & 55.60 & 77.53 & 47.35 & 51.17 & 60.38 & 58.41 \\
 &  & 1, 3 & None & 11.369 & 14.463 & 61.44 & 78.16 & 47.35 & 51.13 & 64.88 & 60.59 \\
 &  & 1, 2, 3 & None & 11.063 & 14.039 & 67.01 & 76.94 & 49.49 & 52.86 & 66.77 & 62.61 \\
\midrule
\multirow{6}{*}{Huginn} & \multirow{6}{*}{RTN} & -- & None & 11.571 & 14.313 & 25.74 & 64.48 & 30.80 & 44.65 & 59.91 & 45.12 \\
 &  & 1 & All & 11.628 & 14.321 & 24.64 & 61.74 & 30.29 & 44.33 & 58.72 & 43.95 \\
 &  & 1 & Selective & 11.411 & 14.127 & 23.41 & 64.31 & 30.97 & 44.68 & 58.72 & 44.42 \\
 &  & 16 & None & 11.564 & 14.305 & 25.68 & 64.27 & 31.06 & 44.61 & 59.75 & 45.07 \\
 &  & 10, 22 & None & 11.550 & 14.290 & 25.69 & 64.35 & 30.97 & 44.59 & 59.43 & 45.01 \\
 &  & 11, 17, 26 & None & 11.493 & 14.229 & 25.66 & 64.44 & 31.31 & 44.69 & 59.59 & 45.14 \\
\midrule
\multirow{5}{*}{Dory1.0-4B} & \multirow{5}{*}{RTN} & -- & None & 16.561 & 20.068 & 47.69 & 68.69 & 36.09 & 46.22 & 60.22 & 51.78 \\
 &  & 1 & All & 12.429 & 14.814 & 59.92 & 73.95 & 43.34 & 51.63 & 65.27 & 58.82 \\
 &  & 2 & None & 16.140 & 19.422 & 48.23 & 69.28 & 36.35 & 47.03 & 60.85 & 52.35 \\
 &  & 1, 2 & None & 16.069 & 19.167 & 48.26 & 69.44 & 36.95 & 47.18 & 61.56 & 52.68 \\
 &  & 1, 2, 4 & None & 11.610 & 14.074 & 61.19 & 74.45 & 44.03 & 53.04 & 65.98 & 59.74 \\
\midrule
\multirow{6}{*}{Inkling-2-Mini} & \multirow{6}{*}{RTN} & -- & None & 7.115 & 9.801 & 75.20 & 87.50 & 62.20 & 57.30 & 69.22 & 70.28 \\
 &  & 1 & All & 6.968 & 9.604 & 76.04 & 87.96 & 62.54 & 57.82 & 70.96 & 71.06 \\
 &  & 1 & Selective & 6.966 & 9.603 & 76.20 & 88.01 & 62.88 & 57.71 & 71.98 & 71.36 \\
 &  & 1, 3 & All & 6.882 & 9.499 & 76.74 & 88.51 & 63.82 & 58.31 & 72.14 & 71.90 \\
 &  & 2 & None & 6.983 & 9.643 & 76.57 & 87.88 & 62.20 & 58.00 & 70.40 & 71.01 \\
 &  & 1, 3 & None & 6.902 & 9.528 & 76.79 & 88.22 & 63.23 & 58.15 & 71.82 & 71.64 \\
\midrule
\multirow{3}{*}{Ouro-2.6B} & \multirow{3}{*}{GPTQ} & 3 & None & 12.308 & 15.784 & 54.61 & 77.86 & 47.27 & 51.38 & 62.51 & 58.73 \\
 &  & 1, 3 & None & 11.517 & 14.487 & 60.06 & 79.00 & 49.57 & 51.63 & 65.04 & 61.06 \\
 &  & 1, 2, 3 & None & 11.159 & 14.044 & 65.20 & 79.29 & 48.81 & 53.01 & 66.61 & 62.58 \\
\bottomrule
\end{tabular*}
\end{table}

We use the same windows for anchor selection (Table~\ref{tab:abl-positions}) and the stability analysis (Table~\ref{tab:abl-single}).

\begin{table}[htbp]
\caption{WikiText-2 / C4 perplexity for fixed and calibrated anchor sets. First and Last use the first or last $k$ loops. Uniform spaces the anchors evenly and includes the last loop. We recalibrate anchor positions when reuse is disabled.}
\label{tab:abl-positions}
\centering
\footnotesize
\setlength{\tabcolsep}{1.7pt}
\setlength{\aboverulesep}{1pt}
\setlength{\belowrulesep}{1pt}
\begin{tabular*}{\linewidth}{@{\extracolsep{\fill}}llcccccccc@{}}
\toprule
 & & & \multicolumn{3}{c}{Fixed positions with reuse} & \multicolumn{2}{c}{EchoQuant} & \multicolumn{2}{c}{Without reuse} \\
\cmidrule(lr){4-6}\cmidrule(lr){7-8}\cmidrule(l){9-10}
\textbf{Model} & Quantizer & $k$ & First & Last & Uniform & Loops & PPL & Loops & PPL \\
\midrule
\multirow{6}{*}{Ouro-2.6B} & \multirow{3}{*}{RTN} & 1 & 11.599/14.787 & 10.349/13.946 & 10.349/13.946 & 3 & 9.963/13.370 & 4 & 10.349/13.946 \\
 &  & 2 & 10.254/13.352 & 9.454/12.883 & 9.198/12.608 & 1,3 & 8.936/11.814 & 1,4 & 10.018/12.895 \\
 &  & 3 & 8.775/11.638 & 9.052/12.351 & 8.700/11.615 & 1,2,3 & 8.775/11.638 & 1,3,4 & 8.776/11.728 \\
\cmidrule{2-10}
 & \multirow{3}{*}{GPTQ} & 1 & 11.859/15.071 & 10.395/13.849 & 10.395/13.849 & 3 & 9.794/13.118 & 4 & 10.395/13.849 \\
 &  & 2 & 9.493/12.385 & 9.418/12.758 & 9.199/12.468 & 1,3 & 8.716/11.616 & 1,4 & 9.768/12.739 \\
 &  & 3 & 8.575/11.432 & 9.001/12.239 & 8.559/11.481 & 1,2,3 & 8.575/11.432 & 1,3,4 & 8.637/11.579 \\
\midrule
\multirow{6}{*}{Huginn} & \multirow{3}{*}{RTN} & 1 & 11.411/14.127 & 11.044/13.750 & 11.044/13.750 & 16 & 10.061/12.720 & 32 & 11.044/13.750 \\
 &  & 2 & 11.311/14.051 & 10.642/13.350 & 10.002/12.663 & 10,22 & 9.895/12.568 & 31,32 & 10.642/13.350 \\
 &  & 3 & 10.942/13.611 & 10.381/13.087 & 9.882/12.554 & 11,17,26 & 9.865/12.534 & 30,31,32 & 10.381/13.087 \\
\cmidrule{2-10}
 & \multirow{3}{*}{GPTQ} & 1 & 11.224/13.937 & 10.880/13.602 & 10.880/13.602 & 17 & 9.914/12.570 & 32 & 10.880/13.602 \\
 &  & 2 & 11.164/13.881 & 10.492/13.222 & 9.866/12.517 & 11,22 & 9.763/12.409 & 31,32 & 10.492/13.222 \\
 &  & 3 & 10.765/13.407 & 10.244/12.973 & 9.755/12.400 & 9,20,26 & 9.736/12.384 & 30,31,32 & 10.244/12.973 \\
\midrule
\multirow{6}{*}{Dory1.0-4B} & \multirow{3}{*}{RTN} & 1 & 12.429/14.814 & 11.703/14.373 & 11.703/14.373 & 2 & 11.570/13.906 & 4 & 11.703/14.373 \\
 &  & 2 & 11.619/13.847 & 11.585/13.948 & 11.570/13.872 & 1,2 & 11.619/13.847 & 3,4 & 11.585/13.948 \\
 &  & 3 & 11.611/13.877 & 11.573/13.880 & 11.628/13.868 & 1,2,4 & 11.605/13.870 & 2,3,4 & 11.573/13.880 \\
\cmidrule{2-10}
 & \multirow{3}{*}{GPTQ} & 1 & 11.847/13.939 & 10.732/13.640 & 10.732/13.640 & 2 & 10.651/13.192 & 4 & 10.732/13.640 \\
 &  & 2 & 10.701/13.150 & 10.615/13.196 & 10.632/13.143 & 1,2 & 10.701/13.150 & 3,4 & 10.615/13.196 \\
 &  & 3 & 10.687/13.150 & 10.636/13.146 & 10.710/13.131 & 1,2,4 & 10.683/13.149 & 2,3,4 & 10.636/13.146 \\
\midrule
\multirow{4}{*}{Inkling-2-Mini} & \multirow{2}{*}{RTN} & 1 & 6.966/9.603 & 6.957/9.609 & 6.957/9.609 & 2 & 6.935/9.580 & 3 & 6.957/9.609 \\
 &  & 2 & 6.897/9.519 & 6.881/9.516 & 6.881/9.501 & 1,3 & 6.881/9.501 & 2,3 & 6.881/9.516 \\
\cmidrule{2-10}
 & \multirow{2}{*}{GPTQ} & 1 & 6.905/9.525 & 6.887/9.532 & 6.887/9.532 & 2 & 6.873/9.497 & 3 & 6.887/9.532 \\
 &  & 2 & 6.838/9.445 & 6.818/9.434 & 6.820/9.425 & 1,3 & 6.820/9.425 & 2,3 & 6.818/9.434 \\
\bottomrule
\end{tabular*}
\end{table}

\begin{table}[htbp]
\caption{WikiText-2 / C4 perplexity with one anchor. Bold marks the position chosen on calibration data. Stability measures how often the same position wins when we resample the 32 calibration windows 2,000 times with the reuse decisions fixed.}
\label{tab:abl-single}
\centering
\small
\setlength{\tabcolsep}{2.2pt}
\setlength{\aboverulesep}{1pt}
\setlength{\belowrulesep}{1pt}
\begin{tabular*}{\linewidth}{@{\extracolsep{\fill}}llccccc@{}}
\toprule
\textbf{Model} & Quantizer & Loop 1 & Loop 2 & Loop 3 & Loop 4 & Stability \\
\midrule
\multirow{3}{*}{Ouro-2.6B} & RTN & 11.599/14.787 & 11.563/15.323 & \textbf{9.963/13.370} & 10.349/13.946 & 100\% \\
 & GPTQ & 11.859/15.071 & -- & \textbf{9.794/13.118} & 10.395/13.849 & 100\% \\
 & LoopQuant & 8.803/11.770 & -- & \textbf{8.290/11.318} & 8.551/11.625 & 99.9\% \\
\midrule
Dory1.0-4B & RTN & 12.429/14.814 & \textbf{11.570/13.906} & 11.613/14.002 & 11.703/14.373 & 100\% \\
\bottomrule
\end{tabular*}
\end{table}

\paragraph{Static Mixed Precision.}
For Table~\ref{tab:abl-static}, we fit 3-bit and 4-bit weights separately with LoopQuant. For each matrix, we measure how much 4-bit weights reduce squared output error on 16 calibration windows across all loops. We solve a 0/1 knapsack problem to maximize the total reduction under each read budget. We score matrices both with and without normalization by the squared output norm and select the allocation with lower KL divergence on 32 calibration windows. The three allocations assign 4 bits to 89, 205, and 281 of 336 matrices, respectively.

\setlength{\intextsep}{6pt}

\begin{table}[htbp]
\caption{Static mixed precision and EchoQuant on \mbox{Ouro-2.6B} with LoopQuant. Read and Stored are in bits per shared weight, with reads averaged over loops. Avg.\ is the mean accuracy across the five tasks.}
\label{tab:abl-static}
\centering
\small
\setlength{\tabcolsep}{2.2pt}
\setlength{\aboverulesep}{1pt}
\setlength{\belowrulesep}{1pt}
\begin{tabular*}{\linewidth}{@{\extracolsep{\fill}}clccccc@{}}
\toprule
 & & & \multicolumn{2}{c}{PPL $\downarrow$} & \multicolumn{2}{c}{Accuracy (\%) $\uparrow$} \\
\cmidrule(lr){4-5}\cmidrule(l){6-7}
Read & \textbf{Method} & Stored & Wiki2 & C4 & MMLU & Avg. \\
\midrule
\multirow{2}{*}{3.412} & Static mixed precision & 3.413 & 8.582 & 11.642 & 62.49 & 63.42 \\
 & EchoQuant & 4.164 & \textbf{8.290} & \textbf{11.318} & \textbf{65.58} & \textbf{64.19} \\
\midrule
\multirow{3}{*}{3.662} & Static mixed precision & 3.663 & 8.321 & 11.350 & 65.28 & 64.99 \\
 & EchoQuant w/o reuse & 4.164 & 8.238 & 11.246 & -- & 64.22 \\
 & EchoQuant & 4.164 & \textbf{7.989} & \textbf{10.946} & \textbf{69.76} & \textbf{66.00} \\
\midrule
\multirow{2}{*}{3.912} & Static mixed precision & 3.913 & 8.146 & 11.130 & 67.58 & 65.23 \\
 & EchoQuant & 4.164 & \textbf{7.905} & \textbf{10.847} & \textbf{69.50} & \textbf{65.85} \\
\bottomrule
\end{tabular*}
\end{table}

\paragraph{GPTQ Calibration.}
In Table~\ref{tab:abl-gptq}, the first procedure updates inputs after quantizing each layer. For the second, we sum the Hessians over all loops using inputs from the unquantized model, following the calibration approach of \citet{li2026quantizingloopedtransformersfeedback}.

\begin{table}[htbp]
\caption{WikiText-2 / C4 perplexity on \mbox{Ouro-2.6B} under two GPTQ calibration procedures.}
\label{tab:abl-gptq}
\centering
\small
\setlength{\tabcolsep}{2.2pt}
\setlength{\aboverulesep}{1pt}
\setlength{\belowrulesep}{1pt}
\begin{tabular*}{\linewidth}{@{\extracolsep{\fill}}lccccc@{}}
\toprule
 & & \multicolumn{3}{c}{EchoQuant} & \\
\cmidrule(lr){3-5}
\textbf{Hessian inputs} & 3-bit & $k=1$ & $k=2$ & $k=3$ & 4-bit \\
\midrule
First loop, updated layer by layer & 12.193/15.314 & 9.794/13.118 & 8.716/11.616 & 8.575/11.432 & 8.450/11.334 \\
All loops, unquantized model & 10.252/13.305 & 9.505/12.785 & 8.579/11.439 & 8.371/11.223 & 8.233/11.112 \\
\bottomrule
\end{tabular*}
\end{table}

\subsection{System Evaluation}
\label{app:system-control}

Table~\ref{tab:full-read-control} reports speedups over full 4-bit reads on the same GPU at the same batch size. We tune each schedule separately. We count bytes read from weights (including the output projection and metadata), the KV cache, and cached anchor inputs and outputs. At batch size 1, one anchor reduces estimated reads per step from 5.73 to 4.81\,GB on \mbox{Ouro-2.6B}, 29.84 to 23.42\,GB on Huginn, and 5.35 to 4.66\,GB on \mbox{Dory1.0-4B}.

\begin{table}[!htbp]
\centering
\caption{Decoding speedup from reducing weight reads within EchoQuant. The full-read latency is for batch size 1.}
\label{tab:full-read-control}
\small
\setlength{\tabcolsep}{3pt}
\setlength{\aboverulesep}{1pt}
\setlength{\belowrulesep}{1pt}
\begin{tabular*}{\linewidth}{@{\extracolsep{\fill}}llccccccc@{}}
\toprule
 & & \multicolumn{1}{c}{Full reads} & \multicolumn{4}{c}{1 anchor} & \multicolumn{2}{c}{Batch size 1} \\
\cmidrule(lr){3-3}\cmidrule(lr){4-7}\cmidrule(l){8-9}
\textbf{Model} & \textbf{GPU} & (ms) & Batch 1 & Batch 8 & Batch 16 & Batch 32 & 2 anchors & 3 anchors \\
\midrule
\multirow{2}{*}{Ouro-2.6B} & RTX 5090 & 3.40 & $1.17\times$ & $1.06\times$ & $1.02\times$ & $1.02\times$ & $1.09\times$ & $1.04\times$ \\
 & RTX PRO 6000 & 3.52 & $1.14\times$ & $1.06\times$ & $1.02\times$ & $1.01\times$ & $1.07\times$ & $1.03\times$ \\
\midrule
\multirow{2}{*}{Huginn} & RTX 5090 & 18.07 & $1.24\times$ & $1.21\times$ & $1.14\times$ & $1.05\times$ & $1.23\times$ & $1.22\times$ \\
 & RTX PRO 6000 & 18.67 & $1.27\times$ & $1.16\times$ & $1.12\times$ & $1.06\times$ & $1.26\times$ & $1.24\times$ \\
\midrule
\multirow{2}{*}{Dory1.0-4B} & RTX 5090 & 3.19 & $1.11\times$ & $1.02\times$ & $1.01\times$ & $1.04\times$ & $1.07\times$ & $1.03\times$ \\
 & RTX PRO 6000 & 3.34 & $1.08\times$ & $1.03\times$ & $1.02\times$ & $1.02\times$ & $1.04\times$ & $1.02\times$ \\
\bottomrule
\end{tabular*}

\end{table}


\end{document}